\documentclass[10pt,letterpaper]{article}
\usepackage[T1]{fontenc}
\usepackage{tgtermes}

\usepackage[letterpaper,left=0.72in,right=0.72in,top=0.70in,bottom=0.78in,footskip=0.33in]{geometry}
\usepackage{amsmath,graphicx,booktabs,array,microtype}
\usepackage{algorithm,algpseudocode}
\usepackage{cite}
\usepackage[table]{xcolor}
\usepackage[font=small,labelfont=bf,labelsep=period]{caption}
\usepackage[colorlinks=true,allcolors=link]{hyperref}
\usepackage{xurl}
\definecolor{band}{HTML}{EAF2F2}
\definecolor{link}{HTML}{245969}

\newcommand{\PaperAuthorMetadata}{Tongxu Zhang; Peng Wang; Songze Zhang; Jingyi Lyu; Caizhi Liao; Hongjian Shi}
\newcommand{\PaperAuthorBlock}{%
{\large Tongxu Zhang\textsuperscript{1,2,3,*},
Peng Wang\textsuperscript{1,2,*},
Songze Zhang\textsuperscript{1,2}\\[2pt]
Jingyi Lyu\textsuperscript{1,2},
Caizhi Liao\textsuperscript{3},
Hongjian Shi\textsuperscript{1}\par}
\vspace{5pt}
{\small\textsuperscript{1}Guangdong Provincial Key Laboratory of Interdisciplinary Research and\\
Application for Data Science, Beijing Normal-Hong Kong Baptist University\\[2pt]
\textsuperscript{2}Hong Kong Baptist University\qquad
\textsuperscript{3}Shenzhen University of Advanced Technology\par}
\vspace{3pt}
{\footnotesize * Equal contribution.\par
Project repository: \url{https://github.com/jukieCheung/MedSegHarness}\par}%
}

\newcommand{\DirectTaskText}{Outline the left ventricular blood pool (LV cavity, endocardial border, include papillary muscles within the cavity) in the assigned short-axis target MRI. Start with get\_\allowbreak{}view, cursor 'start' and view 'target'. Each returned image has native pixel rulers: x increases rightwards, y downwards. Use the cursor returned by each image for the next call.}

\newcommand{\DirectOutputText}{Delineate the original target in native coordinates. After the allocated views, call segment\_\allowbreak{}polygon exactly once with the latest cursor and raw\_\allowbreak{}json, a JSON string containing case\_\allowbreak{}id, phase\_\allowbreak{}id, slice\_\allowbreak{}index, image\_\allowbreak{}width, image\_\allowbreak{}height from the target, coordinate\_\allowbreak{}space='native\_\allowbreak{}image\_\allowbreak{}pixel\_\allowbreak{}xy', structure='LV\_\allowbreak{}cavity', status and polygon\_\allowbreak{}xy. Use 3 to 32 distinct integer vertices in boundary order and repeat the first to close. Use status ok or uncertain for a contour, ok with [] if confident the cavity is absent, or abstain with [] if unable to delineate. Your first submission is final.}

\newcommand{\DirectPolicyZero}{Use the single target view.}

\newcommand{\DirectPolicyOne}{After the target, request zoom at the default center and then other\_\allowbreak{}phase.}

\newcommand{\DirectPolicyTwo}{Use two distinct available context views. Commit both before seeing either, by using also\_\allowbreak{}commit on the second request. Then follow the committed plan.}

\newcommand{\DirectPolicyThree}{Use two more image slots. Choose each based on the most recent observation. You can reread a previously seen view by its native coordinates. Zoom takes an optional native center\_\allowbreak{}xy.}

\newcommand{\DirectPolicyFour}{Use two more image slots. Choose each based on the most recent observation. You can reread a previously seen view by its native coordinates or revisit a stored image using view=revisit and its image\_\allowbreak{}id from the durable evidence index. Each reread spends one image slot. Zoom takes an optional native center\_\allowbreak{}xy.}

\newcommand{\InteractiveTaskText}{Segment the left ventricular blood pool on the assigned short-axis target MRI, including papillary muscles within the cavity. Call inspect with view=target and cursor=start. Reread the returned target geometry: use native integer (x,y) pixels for all edits. The native image is centered on a 512-pixel canvas. MedSAM2 will apply each box (xmin,ymin,xmax,ymax) or positive/negative point (x,y) to the original target and return its current segmentation in green. You may inspect evidence before or after editing. You have at most five segmentation calls. Inspect the boundary and correct it if needed. Call finish with the chosen mask version. Version 0 means no visible LV on the target. Never delineate a context image. Always pass the cursor of the latest successful action. The returned rectangle specifies where the native image maps onto the grounding canvas.}

\newcommand{\InteractivePolicyTarget}{Use the target image and its segmentation feedback.}

\newcommand{\InteractivePolicyFixed}{Inspect a neighboring slice (next if available, otherwise previous), then other\_\allowbreak{}phase. Use both before finishing.}

\newcommand{\InteractivePolicyActive}{Use two distinct available context images. Choose the second after seeing the first. Context can be inspected before or after an edit.}

\hypersetup{pdftitle={MedSegHarness: A Harness for Direct and Interactive Cardiac Segmentation with Slice and Phase Context},pdfauthor={\PaperAuthorMetadata}}
\input glyphtounicode
\pdfglyphtounicode{Delta}{0394}
\newcommand{\DiceChange}{\ensuremath{\Delta D}}
\newcommand{\Num}[1]{\ensuremath{#1}}
\newcommand{\CI}[2]{\ensuremath{[{#1},\,{#2}]}}
\newcommand{\EstCI}[3]{\Num{#1}\,\allowbreak\CI{#2}{#3}}

\newcommand{\ModelSol}{OpenAI GPT-6.1 Sol}
\newcommand{\ModelHy}{Tencent Hy4 flash}
\newcommand{\ModelLuna}{OpenAI GPT-6 Luna}

\newcommand{\MainCaption}{\textbf{Direct and Interactive LV segmentation under matched evidence policies.} Each block uses the same patients and slice--phase targets across controllers. MedSAM-Agent uses its released interactive policy with the shared decoder.}
\newcommand{\MainNotes}{Slots count intensity views, including the target. Mask feedback is available for up to five edits. Dice and IoU weight patients equally. \DiceChange{} is the paired gain over the same controller's target-only policy in that mode, calculated before rounding. MedSAM-Agent receives the target and mask feedback. Valid (\%) counts protocol-compliant outputs among assigned targets. Bold marks the highest unrounded Dice within each controller, mode and cohort.}

\newcommand{\acdcasset}{ACDC imagery adapted from Bernard et al.~\cite{acdc} under \href{https://creativecommons.org/licenses/by-nc-sa/4.0/}{CC BY-NC-SA 4.0}.}
\begin{document}
\raggedbottom
\twocolumn[{
\begin{center}
{\LARGE \textbf{M}ed\textbf{S}eg\textbf{H}arness\textbf{: A Harness for Direct and Interactive}\\[2pt]
\textbf{Cardiac Segmentation with Slice and Phase Context}\par}
\vspace{7pt}\PaperAuthorBlock
\end{center}
\begin{center}\begin{minipage}{.94\textwidth}
\small\noindent\textbf{Abstract.}
Cardiac segmentation assigns a mask to a specified image plane, although useful anatomical evidence may lie in neighboring slices or another cardiac phase. MedSegHarness (MSH) controls how a frozen vision--language model acquires this evidence under specified image-view budgets while keeping the prediction target fixed. The model either draws a contour directly or prompts a shared frozen mask decoder and reviews its predictions. We compare prescribed context, precommitted selection, sequential inspection and indexed replay. Across 50 ACDC and 136 M\&Ms test patients, a fixed central zoom and opposite-phase view improved direct segmentation for all three evaluated models. For \ModelSol{}, Dice increased from 0.690 to 0.750 on ACDC and from 0.519 to 0.616 on M\&Ms, with larger gains on visible end-systolic cavities. In interactive segmentation, a fixed neighboring slice and opposite-phase view increased Dice from 0.649 to 0.682 on ACDC and from 0.543 to 0.648 on M\&Ms. Active view selection changed Dice by \(+0.005\) and \(-0.017\), respectively, relative to the fixed pair. In all 4,061 active sessions that included an edit, this model inspected both context views before placing its first box. These results distinguish the benefit of access to context from the effects of sequential selection, which depend on the controller and cohort.
\end{minipage}\end{center}
\vspace{3pt}
\begin{minipage}{\textwidth}
\centering\captionsetup{type=figure}
\includegraphics[width=\linewidth]{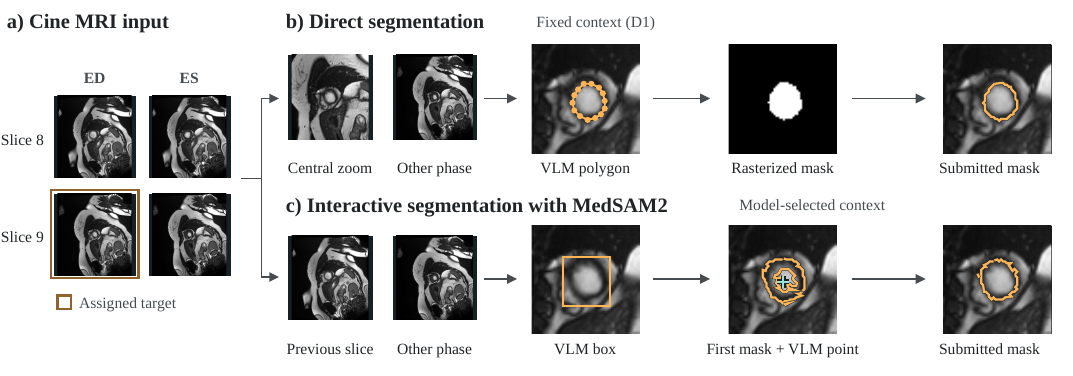}
\caption{\textbf{Two routes from cine MRI to a left ventricular mask.} The outlined frame is the assigned target. ED and ES denote end diastole and end systole. With fixed context, \ModelSol{} draws a polygon on that target (b). With active context, it places a box, reviews the first MedSAM2 mask and adds a positive point before submitting (c). Both routes show recorded actions on the same target. \acdcasset}\label{fig:workflow}
\end{minipage}
\vspace{9pt}
}]

\section{Introduction}
\begin{table*}[t]\centering
\caption{\MainCaption}\label{tab:main}
\small\setlength{\tabcolsep}{2.5pt}\renewcommand{\arraystretch}{1.04}
\begin{tabular*}{\linewidth}{@{\extracolsep{\fill}}llcrrrrrrrr@{}}\toprule
 & & & \multicolumn{4}{c}{\textbf{ACDC}} & \multicolumn{4}{c}{\textbf{M\&Ms}}\\
\cmidrule(lr){4-7}\cmidrule(l){8-11}
Controller & Evidence policy & Slots & Dice & IoU & \DiceChange{} & Valid (\%) & Dice & IoU & \DiceChange{} & Valid (\%)\\
\midrule
\rowcolor{band}\multicolumn{3}{l}{\strut \textbf{Direct segmentation}\enspace Model-drawn polygon} & \multicolumn{4}{c}{50 patients / 1,076 targets} & \multicolumn{4}{c}{136 patients / 3,242 targets} \\
\addlinespace[2.5pt]
\textbf{OpenAI GPT-6.1 Sol} & D0 Target only & 1 & 0.690 & 0.613 & \textemdash & 99.8 & 0.519 & 0.457 & \textemdash & 98.1 \\
 & D1 Fixed zoom + phase & 3 & \textbf{0.750} & 0.676 & \Num{+0.060} & 99.9 & \textbf{0.616} & 0.553 & \Num{+0.096} & 98.5 \\
 & D2 Commit two views & 3 & 0.737 & 0.661 & \Num{+0.047} & 99.6 & 0.577 & 0.515 & \Num{+0.058} & 98.9 \\
 & D3 Sequential choice & 3 & 0.732 & 0.656 & \Num{+0.042} & 99.4 & 0.570 & 0.510 & \Num{+0.051} & 98.7 \\
 & D4 Sequential + indexed replay & 3 & 0.732 & 0.659 & \Num{+0.042} & 99.6 & 0.575 & 0.514 & \Num{+0.056} & 99.0 \\
\addlinespace[2.5pt]
\textbf{Tencent Hy4 flash} & D0 Target only & 1 & 0.204 & 0.133 & \textemdash & 94.0 & 0.178 & 0.120 & \textemdash & 95.2 \\
 & D1 Fixed zoom + phase & 3 & 0.307 & 0.213 & \Num{+0.103} & 94.1 & \textbf{0.268} & 0.192 & \Num{+0.090} & 96.1 \\
 & D2 Commit two views & 3 & 0.291 & 0.201 & \Num{+0.087} & 94.8 & 0.248 & 0.178 & \Num{+0.070} & 95.5 \\
 & D3 Sequential choice & 3 & \textbf{0.316} & 0.225 & \Num{+0.112} & 95.1 & 0.261 & 0.191 & \Num{+0.083} & 95.1 \\
 & D4 Sequential + indexed replay & 3 & 0.304 & 0.217 & \Num{+0.101} & 94.9 & 0.256 & 0.187 & \Num{+0.078} & 95.3 \\
\addlinespace[2.5pt]
\textbf{OpenAI GPT-6 Luna} & D0 Target only & 1 & 0.245 & 0.175 & \textemdash & 96.7 & 0.185 & 0.131 & \textemdash & 97.1 \\
 & D1 Fixed zoom + phase & 3 & 0.371 & 0.270 & \Num{+0.126} & 97.3 & \textbf{0.243} & 0.177 & \Num{+0.058} & 96.0 \\
 & D2 Commit two views & 3 & 0.275 & 0.197 & \Num{+0.031} & 92.1 & 0.189 & 0.133 & \Num{+0.004} & 90.0 \\
 & D3 Sequential choice & 3 & 0.365 & 0.271 & \Num{+0.121} & 96.5 & 0.236 & 0.174 & \Num{+0.051} & 95.2 \\
 & D4 Sequential + indexed replay & 3 & \textbf{0.377} & 0.279 & \Num{+0.133} & 98.3 & 0.242 & 0.177 & \Num{+0.057} & 97.2 \\
\midrule
\rowcolor{band}\multicolumn{3}{l}{\strut \textbf{Interactive segmentation}\enspace Shared mask decoder} & \multicolumn{4}{c}{50 patients / 1,076 targets} & \multicolumn{4}{c}{136 patients / 3,242 targets} \\
\addlinespace[2.5pt]
\textbf{OpenAI GPT-6.1 Sol} & Target + mask feedback & 1 & 0.649 & 0.569 & \textemdash & 99.8 & 0.543 & 0.491 & \textemdash & 100.0 \\
 & Fixed neighbor + phase & 3 & 0.682 & 0.603 & \Num{+0.033} & 100.0 & \textbf{0.648} & 0.594 & \Num{+0.105} & 100.0 \\
 & Sequential choice & 3 & \textbf{0.687} & 0.609 & \Num{+0.038} & 100.0 & 0.631 & 0.577 & \Num{+0.088} & 100.0 \\
\addlinespace[2.5pt]
\textbf{Tencent Hy4 flash} & Target + mask feedback & 1 & 0.195 & 0.136 & \textemdash & 94.6 & 0.176 & 0.174 & \textemdash & 57.3 \\
 & Fixed neighbor + phase & 3 & 0.218 & 0.155 & \Num{+0.023} & 95.2 & \textbf{0.230} & 0.228 & \Num{+0.055} & 74.7 \\
 & Sequential choice & 3 & \textbf{0.227} & 0.162 & \Num{+0.032} & 94.5 & 0.201 & 0.199 & \Num{+0.025} & 65.9 \\
\addlinespace[2.5pt]
\textbf{OpenAI GPT-6 Luna} & Target + mask feedback & 1 & 0.264 & 0.191 & \textemdash & 95.9 & 0.173 & 0.144 & \textemdash & 79.4 \\
 & Fixed neighbor + phase & 3 & 0.280 & 0.203 & \Num{+0.016} & 96.2 & \textbf{0.213} & 0.184 & \Num{+0.040} & 79.4 \\
 & Sequential choice & 3 & \textbf{0.295} & 0.220 & \Num{+0.031} & 94.7 & 0.190 & 0.167 & \Num{+0.017} & 72.6 \\
\midrule
\textbf{MedSAM-Agent} & Released policy + mask feedback & 1 & 0.355 & 0.250 & \textemdash & 100.0 & 0.447 & 0.370 & \textemdash & 100.0 \\
\bottomrule\end{tabular*}

\par\vspace{3pt}\begin{minipage}{\linewidth}\footnotesize\MainNotes\end{minipage}
\end{table*}

Cardiac cine MRI provides anatomical evidence across slices and phases, while ventricular contours support the assessment of cardiac structure and function \cite{bai,ruijsink}. Qin et al. jointly learned motion estimation and segmentation to exploit features from unannotated cardiac sequences \cite{qin}. Ye et al. used continuous spatiotemporal memory to propagate cardiac segmentations, incorporating spatial, temporal and through-plane continuity \cite{ye}. These methods establish the value of modeling relationships between cardiac images \cite{qin,ye}. The same relationships can guide inspection of an ambiguous target: neighboring slices provide evidence of anatomical continuity, while another phase shows changes during contraction \cite{qin,ye}. Through-plane motion means that the latter provides contextual evidence without an exact anatomical correspondence \cite{ye}.

Language-guided segmentation provides several routes from a model response to a boundary \cite{polyformer,lisa,pixellm}. PolyFormer generates polygon vertices autoregressively \cite{polyformer}, whereas LISA connects a segmentation-token embedding to a mask decoder \cite{lisa}. RadContour shows that a frozen multimodal model can localize a target in a volume and trace keyframe contours for geometric assembly \cite{radcontour}. MedSAM-Agent trains a multimodal controller to place spatial prompts and refine returned masks through supervised trajectories and reinforcement learning \cite{agent}. These approaches establish direct contour generation and decoder control as distinct routes to segmentation, with different training requirements and decisions between image input and the final mask \cite{radcontour,agent}.

Visual harnesses make evidence access a controllable part of the system \cite{vstar,sketchpad,vista}. V$^*$ uses language-guided search to inspect details in high-resolution images \cite{vstar}. VISTA preserves original visual observations and lets the model retrieve frames and magnify regions as its reasoning evolves \cite{vista}. In medical question answering, TUNE separates acquiring a segmentation mask, presenting its evidence and accepting an answer update \cite{tune}. We build on these ideas by organizing cardiac observations through slice and phase addresses. Our segmentation task adds a spatial constraint: evidence may be gathered from another plane, but the predicted mask must remain on the assigned native grid.

The open question for a frozen cardiac controller is how much segmentation improves from additional slice--phase evidence, and what further effect comes from choosing and revisiting that evidence. RadContour couples evidence acquisition to volumetric localization and assembly, while MedSAM-Agent learns the prompting policy \cite{radcontour,agent}. To measure the contribution of evidence access, we hold the controller and target plane fixed and compare prescribed, precommitted, sequential and indexed-replay policies under explicit image-slot budgets. Context-enabled policies share the same view allowance. Recording the first and submitted masks further distinguishes improvements in initialization from changes made during review.

MSH evaluates these evidence policies through two output mechanisms for left ventricular (LV) blood-pool segmentation (Fig.~\ref{fig:workflow}). In \textbf{Direct} mode, the controller draws a polygon on the assigned plane, testing its boundary placement from the observed images. In \textbf{Interactive} mode, it prompts a shared frozen decoder, receives mask feedback and decides whether to revise or submit an available version. The modes share the evidence-acquisition interface, with distinct output representations and feedback budgets. MSH records the views, spatial metadata, actions, mask versions and final submission. Reference annotations enter evaluation after inference.

The results distinguish evidence availability, evidence selection and the stage at which mask quality changes. Fixed context improved both segmentation modes for all three controllers on both cohorts (Table~\ref{tab:main}), while the additional benefit of active selection depended on the controller. For \ModelSol{}, the fixed-context gain in Direct mode was larger at end systole than at end diastole on visible cavities. In Interactive mode, the context gain was largely present in the first mask; first and submitted masks had equal Dice in most active sessions. On identical targets under active viewing, this controller achieved higher Dice through direct drawing on ACDC and decoder prompting on M\&Ms. These comparisons provide a controlled account of how a frozen controller uses contextual evidence while preserving the prediction target.

\section{Related Work}\label{sec:related}
\paragraph{Anatomical context in cine MRI.}
Bai et al. used fully convolutional networks to derive cardiac measurements from short- and long-axis MRI, while Ruijsink et al. integrated automated function analysis with quality control \cite{bai,ruijsink}. ACDC supplies ventricular contours at end diastole and end systole, and M\&Ms spans centers, vendors and diseases \cite{acdc,mnms}. Chen et al. identified limited annotations, domain generalization and interpretability as recurring challenges in cardiac segmentation \cite{chenreview}. Qin et al. shared an encoder for motion estimation and segmentation to learn from unlabeled frames \cite{qin}. Ye et al. propagated segmentations through cine sequences using spatiotemporal memory and identified through-plane motion at the base and apex \cite{ye}. These methods incorporate relationships between images during model learning or mask propagation \cite{qin,ye}. MSH controls which indexed images a frozen controller can inspect during inference and evaluates every prediction on its assigned plane.

\paragraph{Medical vision--language learning.}
BiomedCLIP learned biomedical image--text representations from scientific figure--caption pairs \cite{biomedclip}. LLaVA-Med used biomedical image captions and generated instruction data to train a conversational assistant, while Med-Flamingo continued multimodal pretraining on medical publications and textbooks for few-shot question answering \cite{llavamed,medflamingo}. These methods adapt representations or instruction following to medical data \cite{biomedclip,llavamed,medflamingo}. BiomedParse jointly learned biomedical segmentation, detection and recognition with image--mask--text supervision \cite{biomedparse}. MSH instead varies the observations supplied to an existing controller while holding its parameters fixed. The comparison tests how evidence access changes the use of the deployed model's existing capabilities.

\paragraph{How a language model represents a boundary.}
A language model's output representation determines how its decisions become a spatial prediction \cite{polyformer,lisa,pixellm}. PolyFormer generates polygon vertices from an image and a referring expression \cite{polyformer}. LISA connects a segmentation token to a mask decoder, whereas PixelLM decodes embeddings from a segmentation codebook \cite{lisa,pixellm}. GLaMM associates generated text with object masks, and Sa2VA extends language-guided mask generation to images and videos \cite{glamm,sa2va}. In medicine, MedSIGHT decodes learned region codes into masks, while RadContour traces keyframe contours with a frozen multimodal model and assembles a volume geometrically \cite{medsight,radcontour}. UniverSeg conditions segmentation on labeled support examples \cite{universeg}. Our benchmark assigns a fixed target plane and varies access to unlabeled views of the same patient. Direct and Interactive modes test explicit polygon submission and control of a shared decoder, respectively.

\paragraph{Interactive correction and controller decisions.}
Interactive segmenters use spatial input to specify a target and correct its mask \cite{dios,ritm,simpleclick}. Deep Interactive Object Selection encoded positive and negative clicks as distance maps, while f-BRS optimized auxiliary features in response to clicks \cite{dios,fbrs}. RITM incorporated the previous mask during iterative training and inference \cite{ritm}. FocalClick localized updates and preserved correct regions of an existing mask; SimpleClick used a plain vision transformer for click-based segmentation \cite{focalclick,simpleclick}. These approaches define how a segmenter responds to an interaction \cite{focalclick,simpleclick}. MedSAM-Agent additionally learns the controller's spatial actions and stopping decisions through supervised trajectories and reinforcement learning \cite{agent}. MSH evaluates context acquisition around those decisions with a fixed decoder and records the first and submitted masks separately.

\paragraph{Searching for evidence and acting on it.}
ReAct interleaves reasoning with actions that gather external information \cite{react}. VISPROG and ViperGPT compose visual operations through generated programs, while MM-REACT connects a language model to vision experts through a prompt interface \cite{visprog,vipergpt,mmreact}. Visual CoT uses intermediate regions to guide multi-turn inspection, and Visual Sketchpad returns drawn or tool-generated visual artifacts to the reasoning process \cite{visualcot,sketchpad}. V$^*$ uses language-guided search to inspect image details, and VISTA retrieves and magnifies original observations from visual history \cite{vstar,vista}. In medical question answering, TUNE distinguishes acquiring a mask, presenting it and updating an answer \cite{tune}. MSH organizes observations by slice and phase, preserves the target grid, and compares fixed, precommitted, sequential and replay access under explicit budgets. The action record then connects the inspected evidence and mask revisions to segmentation quality.

\section{MSH}\label{sec:method}
MSH provides target-anchored access to slice--phase evidence under an explicit observation budget. A frozen controller requests scan images by address while predicting a mask on the assigned plane. MSH returns each requested view with its spatial metadata and converts the controller's segmentation actions into a mask on that plane. Figure~\ref{fig:workflow} illustrates the two output mechanisms: a directly drawn polygon and a prompted mask decoder. Algorithm~\ref{alg:episode} specifies their shared control loop and mode-specific submission rules.

\subsection{Task and slice--phase evidence}
Each episode takes an assigned short-axis image \(I_\star=I(z_\star,p_\star)\) as its prediction target, where \(z_\star\) is the slice index and \(p_\star\in\{\mathrm{ED},\mathrm{ES}\}\) is the annotated cardiac phase. The output is a binary LV blood-pool mask \(\widehat M:\Omega_\star\to\{0,1\}\) on the target's native pixel grid \(\Omega_\star\).

Spatial and phase context provide two distinct anatomical comparisons. An adjacent slice shows continuity along the ventricular axis, whereas the corresponding slice at the other phase shows the effect of contraction. With \(\bar p_\star\) denoting the other annotated phase, the context addresses are
\begin{equation}\label{eq:context}
\begin{split}
\mathcal C_\star = \{&(z_\star-1,p_\star),\ (z_\star+1,p_\star),\\
                    &(z_\star,\bar p_\star)\}\cap\mathcal I,
\end{split}
\end{equation}
where \(\mathcal I\) contains valid addresses in the scan. At a stack boundary, only the available neighbor can be requested. Phase correspondence uses the published frame indices and the same stack index. Because tissue can move through the plane between ED and ES, the opposite-phase view provides cardiac-cycle context without geometric registration.

\paragraph{Target anchoring.}
The scan provides a family of observations indexed by \(\mathcal I\), while the predicted mask is defined on the assigned grid \(\Omega_\star\). A request can change the observed slice or phase, or magnify the target, but it leaves the prediction grid unchanged. The evaluator always compares the submitted output with the expert annotation on that original grid.

Direct mode provides magnification through a crop of the target image. Its width and height are half the native dimensions, rounded down. The requested center, or the image center by default, determines the crop location. The origin is clamped to keep the complete crop inside the image. Each observation records the image, source slice and phase, crop bounds and display rectangle. This metadata specifies whether an observation changes the anatomical plane or the display scale.

\subsection{Observation history and action control}
MSH controls which observations and actions are available at each step. Let \(H_t\) contain the task, tool responses and actions through step \(t\). Under evidence policy \(h\), the controller \(\pi_\theta\), with frozen parameters \(\theta\), selects an action from the allowed set \(\mathcal A_h(s_t)\). MSH executes the transition \(\mathcal T_h\),
\begin{equation}\label{eq:transition}
\begin{aligned}
a_t &\sim \pi_\theta(\,\cdot\mid H_t),
      & a_t&\in\mathcal A_h(s_t),\\
(o_{t+1},s_{t+1})&=\mathcal T_h(s_t,a_t),
      & H_{t+1}&=H_t\oplus(a_t,o_{t+1}).
\end{aligned}
\end{equation}
Here \(\oplus\) appends the action and its returned observation to the history. State \(s_t\) records the target, observations, remaining image slots and, in Interactive mode, mask versions and remaining edits. Equation~\eqref{eq:transition} describes an accepted transition. A rejected request returns an error and leaves the recorded state unchanged. Both controller and decoder parameters remain frozen, and the protocol supplies no labeled demonstrations.

The evidence policy controls which observations enter \(H_t\) and when they become available to the frozen controller. Image acquisition and segmentation edits have separate budgets. A successful MRI inspection consumes an image slot, including a reread. An interactive edit consumes one decoder call and returns a target-mask overlay. This feedback belongs to the edit budget. Direct D0 permits the target alone, whereas D1--D4 permit three MRI views including the target. Interactive policies use one or three MRI slots and at most five decoder calls. The additional observations must be acquired before a valid final submission, while the number of edits is chosen by the controller. These budgets define the access constraints under which we measure segmentation quality; Section~\ref{sec:cost-method} separately accounts for realized token use and tool interactions.

Action receipts enforce the recorded order of observations and edits. Each successful action returns a receipt that the next action must reference. Before advancing the episode, MSH checks that receipt, the allowed view, native coordinates and remaining budget. It records source and panel hashes, action order and the final submission. Reference masks enter the evaluator after inference, allowing the evidence sequence and mask revisions to be reconstructed independently of the reference annotations.

\begin{algorithm}[t]
\caption{MSH: evidence acquisition and segmentation}\label{alg:episode}
\small
\begin{algorithmic}[1]
\Require Scan \(I\), target \((z_\star,p_\star)\), mode \(\mu\), policy \(h\)
\Require Frozen controller \(\pi_\theta\); Interactive decoder \(f_\phi\)
\Ensure Native-grid mask or terminal status, with action trace
\State \(I_\star\gets I(z_\star,p_\star)\)
\State \(B\gets1\) for target-only viewing, otherwise \(3\)
\State \(C\gets5\) for Interactive, otherwise \(0\)
\State \(s\gets\) \Call{Init}{$I_\star,\mu,h,B,C$}; \(H\gets\) instructions
\While{the controller session is active}
    \State \(a\sim\pi_\theta(\,\cdot\mid H)\)
    \If{\Call{Admissible}{$a,s,h$} is false}
        \State \(H\gets H\oplus(a,\mathrm{error})\); \textbf{continue}
    \EndIf
    \If{\(a\) requests an MRI view}
        \State \(o\gets\) \Call{View}{$I,a,s,h$}; use one MRI slot
    \ElsIf{\(\mu=\mathrm{Direct}\) and \(a\) submits a polygon}
        \State Lock the first raw submission; record \(a\)
        \State \Return \Call{ValidateRasterize}{$a,I_\star$}
    \ElsIf{\(\mu=\mathrm{Interactive}\) and \(a\) requests an edit}
        \State \(e\gets s.E+1\); \((b_e,c_e)\gets\) \Call{Prompt}{$a,s.b$}
        \State \((M_e,L_e)\gets\) \Call{DecodeSelect}{$I_\star,b_e,c_e,s.L$}
        \State Store \(M_e\); \((s.b,s.L,s.E)\gets(b_e,L_e,e)\)
        \State \(o\gets\) target overlay of \(M_e\)
    \ElsIf{\(\mu=\mathrm{Interactive}\) and \(a\) submits version \(v\)}
        \State Record \(a\); \Return \(M_v\)
    \EndIf
    \State \((s,o)\gets\) \Call{RecordReceipt}{$s,a,o$}
    \State \(H\gets H\oplus(a,o)\)
\EndWhile
\State \Return recorded run status
\end{algorithmic}
\vspace{3pt}
\noindent\textsc{Init} fixes the target and initializes the empty mask, counters and decoder state. \textsc{Admissible} checks receipts, policy and budgets; submission requires all \(B\) views. \textsc{View} enforces D2 commitment and D4 retrieval. \textsc{DecodeSelect} applies Eq.~\eqref{eq:decoder}. Overlays use the edit budget; \(v\) selects any recorded mask, including \(M_0\).
\end{algorithm}

\subsection{Direct contour construction}
In Direct mode, the controller predicts a polygon that the evaluator scores on the native pixel grid. The controller views a 320-pixel canvas with native-coordinate rulers and traces the endocardial blood pool, including papillary muscles. A nonempty submission contains 3 to 32 distinct integer vertices in boundary order and repeats the first vertex to close the polygon. The controller can flag its polygon as uncertain, declare an empty cavity, or abstain. MSH locks the first submission, then validates it. A deterministic rasterizer converts a valid contour into the binary mask used for evaluation.

The display transform preserves an explicit route back to native coordinates. For either axis of a Direct crop, let \(r\) and \(w\) be its native origin and extent, and \(d\) and \(s\) its displayed origin and extent. Pixel centers obey
\begin{equation}\label{eq:coordinates}
\xi_{\mathrm{native}}=r+\frac{w}{s}\left(\xi_{\mathrm{display}}-d+\frac12\right)-\frac12.
\end{equation}
The rulers label the native pixel centers, and the controller submits native coordinates even when viewing a magnified crop. Before rasterization, MSH checks the target metadata, explicit polygon closure, coordinate bounds and polygon topology.

For a valid polygon \(V=(v_1,\ldots,v_K,v_1)\), the final mask is
\begin{equation}\label{eq:raster}
\widehat M(x,y)=\mathbf 1\{(x,y)\in\operatorname{inside}(V)\cup\partial V\}.
\end{equation}
Rasterization includes boundary pixels. A valid empty declaration produces the empty mask. Invalid geometry and abstention remain terminal outcomes in the evaluation.

\subsection{Interactive masks and stopping}
In Interactive mode, the controller supplies spatial prompts to a shared frozen decoder. Using a 512-pixel canvas, it places a box, positive point or negative point in native coordinates and inspects the resulting mask on the target. The controller can make up to five edits and submit the latest mask, an earlier version or the initial empty mask. The evaluator scores this selected mask. Appendix~\ref{app:specialists} describes the decoder and reference systems.

Each edit refines a target-specific decoder state. At edit \(e\), \(b_e\) is the latest box, \(c_e\) is the newly supplied labeled point when present, and \(L_{e-1}\) contains the preceding selected mask logits. The frozen MedSAM2 decoder \(f_\phi\) returns candidate masks, logits and predicted quality scores,
\begin{equation}\label{eq:decoder}
\begin{aligned}
\{(M_e^{(j)},L_e^{(j)},\rho_e^{(j)})\}_j
  &=f_\phi(I_\star,b_e,c_e,L_{e-1}),\\
j_e&=\arg\max_j\rho_e^{(j)},\\
(M_e,L_e)&=(M_e^{(j_e)},L_e^{(j_e)}).
\end{aligned}
\end{equation}
A box edit replaces the stored box, while a point edit retains it and supplies a new point with its positive or negative label. Both edits use the preceding selected logits when available. The backend selects the candidate with the highest predicted quality score and returns its overlay to the controller. The controller receives the context images; the decoder processes only the target image \(I_\star\).

Stopping and mask selection are explicit controller decisions. MSH retains the empty mask \(M_0\) and every returned mask. After \(E\) edits, the controller selects a recorded version,
\begin{equation}\label{eq:submission}
v^*\sim\pi_\theta^{\mathrm{submit}}(\,\cdot\mid H_T),\qquad
\widehat M=M_{v^*},\quad v^*\in\{0,\ldots,E\}.
\end{equation}
Here \(T\) is the final tool step. Retaining earlier versions allows the controller to reverse an edit by selecting a previous mask. The controller chooses the version from image feedback and its observation history. The evaluator computes overlap with the reference only after submission.

\subsection{Evidence policies and controlled comparisons}
\begin{table*}[t]\centering
\caption{\textbf{Evidence and action controls.} View lists specify the fixed observations or the available choices. MRI slots include the target; every required view precedes final submission. Interactive mask feedback accompanies each edit. MedSAM-Agent retains its native action and stopping interface.}\label{tab:policies}
\small\setlength{\tabcolsep}{3pt}\begin{tabular*}{\linewidth}{@{\extracolsep{\fill}}llllcc@{}}\toprule
Condition & Additional MRI views & Selection rule & Rereading & MRI slots & Edits\\\midrule
\multicolumn{6}{l}{\textbf{Direct: the controller submits a native-coordinate polygon}}\\
D0 Target only & None & --- & No & 1 & ---\\
D1 Fixed & Zoom, opposite phase & Fixed order & No & 3 & ---\\
D2 Precommitted & Zoom, neighbor, opposite phase & Two choices before feedback & No & 3 & ---\\
D3 Sequential & Zoom, neighbor, phase, target & After each response & Coordinates & 3 & ---\\
D4 Indexed & Zoom, neighbor, phase, target & After each response & Coordinates or index & 3 & ---\\\midrule
\multicolumn{6}{l}{\textbf{Interactive: the controller prompts MedSAM2 and selects a recorded mask}}\\
Target only & None & --- & No & 1 & \(\leq5\)\\
Fixed & Neighbor, opposite phase & Fixed order & No & 3 & \(\leq5\)\\
Active & Neighbor, opposite phase & Two distinct sequential choices & No & 3 & \(\leq5\)\\\midrule
MedSAM-Agent & None & Released policy & --- & 1 & \(\leq5\)\\
\bottomrule\end{tabular*}

\end{table*}

The five Direct policies vary when evidence can influence the next request (Table~\ref{tab:policies}). D0 supplies the target alone. D1 fixes the additional pair to the central zoom followed by the opposite phase. D2 chooses two distinct context views after seeing the target and commits both before either response. D3 chooses its next request after each response and permits coordinate-based rereading. D4 adds retrieval of a stored observation by its image index. All four context policies use the same three-image budget.

Writing \(H_0\) for the history after the target view, the planning distinction is
\begin{equation}\label{eq:planning}
\begin{aligned}
\mathrm{D2}:\quad &(q_1,q_2)\sim\pi_\theta(\,\cdot\mid H_0),\\
\mathrm{D3}:\quad &q_1\sim\pi_\theta(\,\cdot\mid H_0),\\
                 &q_2\sim\pi_\theta(\,\cdot\mid H_0\oplus(q_1,o_1)).
\end{aligned}
\end{equation}
D2 and D3 allocate the same number of MRI slots but differ in when a returned image can influence the second request. D2 commits both requests before either response and requires distinct views; D3 permits response-conditioned selection and coordinate-based rereading. Their paired difference measures the empirical value of these deployed access rules under a shared view budget.

D4 extends sequential acquisition with lookup by image index. Each lookup returns the stored observation and consumes an image slot. The D4--D3 comparison tests the additional indexed retrieval interface. Its contribution is assessed from both the recorded retrieval actions and the paired segmentation outcomes. VISTA motivates retrieval of visual history \cite{vista}. In MSH, every retrieved observation also retains its location in the scan.

The three Interactive policies vary evidence access while retaining the decoder, native prompt format and edit budget. The \emph{target-only} policy receives the target and mask feedback. The \emph{fixed} policy adds the next slice, or the previous slice at the end of the stack, followed by the opposite phase. The \emph{active} policy selects two distinct available context views sequentially and can inspect them before or after an edit. Fixed versus target-only measures the effect of the prescribed context pair. Active versus fixed tests controller-directed choice and ordering at the same MRI observation budget. Across modes the fixed pair differs because magnification is available in Direct.

\section{Experimental design}\label{sec:experiments}
\subsection{Study questions and comparison controls}
We evaluate two questions: whether anatomical context improves a frozen model's direct contour predictions, and whether it improves the model's use of a shared segmentation tool. In Direct mode, target-only D0 is the within-model reference. D1 measures the joint effect of a prescribed zoom and opposite-phase view. D2--D4 vary how the controller obtains evidence under the same image budget. In Interactive mode, fixed versus target-only measures the effect of neighboring anatomy and phase context, while active versus fixed measures the effect of choosing and ordering those views.

The prespecified primary comparisons for \ModelSol{} are D3 versus D0 in Direct, active versus fixed in Interactive, and active versus the released MedSAM-Agent. The comparison with MedSAM-Agent holds the decoder checkpoint and edit limit fixed while varying the controller and its access to context. The cross-mode analysis in Fig.~\ref{fig:cross} matches the target-only, fixed and sequential or active policies on identical slice--phase targets. It compares each deployed output mechanism together with its associated canvas and available views.

\subsection{Cohorts and image preparation}
The eligible cohorts comprise all 50 official ACDC test patients and all 136 patients in the open M\&Ms test release \cite{acdc,mnms}. We assigned every slice at both annotated phases, including empty reference masks.

Within each mode, we compare the controllers and policies in Table~\ref{tab:main} on the full test cohorts, with terminal outcomes frozen on December 6, 2026 (17:44 UTC+8). Both Direct and Interactive include all 50 ACDC and 136 M\&Ms patients. Terminal abstentions and invalid submissions receive a score of zero. Each target has a terminal outcome under every required policy. After reviewing 13 early ACDC cases, we adopted the first deployment as the reporting unit; the original protocol specified a mean over three deployments.

The Direct cohorts contain 1,076 ACDC and 3,242 M\&Ms slice--phase targets. The Interactive cohorts contain 1,076 and 3,242 targets, respectively. Each within-mode comparison shares all targets and reference masks. Cross-mode comparisons use the cohort intersection.

All policies assigned to a target share the same intensity preparation and evaluation grid. We window intensities using the target slice's first and ninety-ninth percentiles, apply those limits to every contextual view and encode the images as grayscale panels. Direct cropping and Interactive resizing affect the displayed images. The native grid and source geometry are retained, and every output mask is evaluated on the original target grid.

\subsection{Controllers and reference systems}
We evaluated \ModelSol{} and \ModelLuna{} through Codex with Extra High and Medium reasoning effort, respectively \cite{gptsol,gptluna}, and \ModelHy{} through the provider-managed CodeBuddy setting \cite{hy4}. Each model received each patient once per deployment. The free and credit-billed Tencent endpoints were pooled as routes to the same model, according to the study owner's identification. Pretraining exposure to these benchmarks is unknown for the hosted models.

Each target-policy assignment starts a separate controller session with the same anatomical definition and coordinate instructions. Within each mode, the three general-purpose controllers share the image renderer, action schemas and output checks. We retain the account route for every session and count each assigned patient once per model.

Appendix~\ref{app:prompts} provides the benchmark task prompts, policy-specific instructions and tool feedback fields. The complete prompt strings accompany the LaTeX source archive.

Table~\ref{tab:main} compares the released MedSAM-Agent with MSH controllers on the same targets, frozen MedSAM2 checkpoint and five-edit budget. Both the released agent and the MSH target-only controllers see one MRI plane and receive mask feedback. MedSAM-Agent uses its native action parser and stopping rule and submits the last mask. MSH lets the controller select any recorded version. We assess the contribution of additional MRI views by comparing policies within each MSH controller. Appendix~\ref{app:specialists} reports supervised segmenters and automatic-box reference systems.

\subsection{Endpoints and paired estimation}
Dice and intersection over union (IoU) measure overlap on each native target \cite{taha}. We report overlap, boundary distance and terminal validity to distinguish spatial accuracy from output failures, following problem-specific metric selection principles \cite{metricsreloaded}. For prediction \(P\) and reference \(R\),
\begin{equation}\label{eq:overlap}
  D = \frac{2\lvert P\cap R\rvert}{\lvert P\rvert+\lvert R\rvert},
  \qquad J = \frac{\lvert P\cap R\rvert}{\lvert P\cup R\rvert}.
\end{equation}
A valid pair of empty masks scores one on both metrics. For binary masks \(J=D/(2-D)\) on each target. We average each metric within patients and then weight patients equally. Protocol validity is the percentage of assigned targets with a valid output. Brackets report pointwise 95\% confidence intervals (CIs). We use nonparametric bootstrap estimation \cite{efron}. We resample patients within each cohort 20,000 times (seed 20261124) and take the 2.5th and 97.5th percentiles of the paired estimates.

The patient is the statistical unit because slices and phases from the same scan share anatomy. Let \(\mathcal S_i\) contain all assigned slice--phase targets of patient \(i\), and let \(D_{i,s,m,h}\) denote Dice for model \(m\) under policy \(h\), including the terminal-failure scoring rule above. We first average over targets within a patient and then over patients,
\begin{equation}\label{eq:aggregation}
\begin{aligned}
d_{i,m,h}&=\frac{1}{|\mathcal S_i|}\sum_{s\in\mathcal S_i}D_{i,s,m,h},\\
\bar D_{m,h}&=\frac{1}{N}\sum_{i=1}^{N}d_{i,m,h}.
\end{aligned}
\end{equation}
IoU is computed before either averaging step with the same patient weights. Each paired bootstrap draw uses the same sampled patients for both compared configurations. Boundary-distance analyses use valid pairs of nonempty masks and report their eligible target counts alongside the result.

We test the three prespecified contrasts within each cohort by flipping the signs of paired patient differences in 20,000 Monte Carlo draws. Table~\ref{tab:paired} reports two-sided \(p\) values and their Holm adjustments \cite{holm}. The 95\% bootstrap intervals are pointwise.

\paragraph{Direct gap closure.}
Write \(\bar D_{m,h}\) for mean Dice across patients for model \(m\) under policy \(h\). Let \(0\) denote target-only viewing and \(S\) denote \ModelSol{}. The absolute gain and gap closure ratio are
\begin{equation}\label{eq:gap}
  \Delta_{m,h}=\bar D_{m,h}-\bar D_{m,0},\qquad
  G_{m,h}=\frac{\Delta_{m,h}}{\bar D_{S,0}-\bar D_{m,0}} .
\end{equation}
This post hoc ratio measures the fraction of a model's target-only deficit recovered by context. It applies to \(m\ne S\), with \(G=1\) indicating that the context-assisted model reaches the target-only reference. Each bootstrap draw computes the numerator and denominator on the same sampled patients.

\subsection{Phase and revision analyses}
The phase analysis measures whether the effect of fixed context differs between the annotated cardiac phases. For each patient and model, we pair D1 and D0 on expert-positive targets at phase \(p\). With \(\mathcal S^+_{i,p}\) denoting those targets, define
\begin{equation}\label{eq:phase}
\begin{aligned}
\delta_{i,p}&=\frac{1}{|\mathcal S^+_{i,p}|}
\sum_{s\in\mathcal S^+_{i,p}}(D_{i,s,m,\mathrm{D1}}-D_{i,s,m,\mathrm{D0}}),\\
\delta_{\mathrm{phase}}&=\frac{1}{N}\sum_i(\delta_{i,\mathrm{ES}}-\delta_{i,\mathrm{ED}}).
\end{aligned}
\end{equation}
We include patients with expert-positive targets at both phases. Figure~\ref{fig:mechanism}a shows the patient distributions of this joint zoom-and-opposite-phase intervention.

The revision analysis separates improvements in the initial mask from changes made during review. Let \(F_{i,h}\) and \(Q_{i,h}\) denote patient \(i\)'s first-scored and submitted Dice under policy \(h\), using the same validity and empty-mask conventions. The review gain is \(r_{i,h}=Q_{i,h}-F_{i,h}\), giving the exact decomposition
\begin{equation}\label{eq:decomposition}
\begin{aligned}
\Delta F_i&=F_{i,\mathrm{fixed}}-F_{i,\mathrm{target}},\\
\Delta r_i&=r_{i,\mathrm{fixed}}-r_{i,\mathrm{target}},\\
Q_{i,\mathrm{fixed}}-Q_{i,\mathrm{target}}&=\Delta F_i+\Delta r_i.
\end{aligned}
\end{equation}
Equation~\eqref{eq:decomposition} is an exact additive accounting of observed outcomes: the difference in submitted Dice equals the difference in first-mask Dice plus the difference in subsequent review gain. It locates quality changes within the action sequence. Causal attribution to a particular view or edit would require independently varying that operation, because context can change the initial prompt before any revision. Figure~\ref{fig:mechanism}c shows the initialization and review components alongside their total. The action trace records the views acquired before the first edit and the number of edits. Retrospective scoring then determines whether the submitted mask improves, preserves or reduces Dice relative to the first score. Table~\ref{tab:review} and Fig.~\ref{fig:timing} relate these decisions to mask quality using the frozen runs.

\subsection{Resource accounting}\label{sec:cost-method}
We measure the tokens and tool interactions required by each target-policy assignment. The token endpoint is the terminal CLI usage record: input tokens \(T_{\mathrm{in}}\), output tokens \(T_{\mathrm{out}}\), and their sum \(C=T_{\mathrm{in}}+T_{\mathrm{out}}\). Cached reads are included in input tokens, and reported reasoning tokens are included in output tokens. These counters describe the complete controller session, including repeated history processed across tool exchanges. Cached share is the ratio of patient-mean cached input to patient-mean total input. Within each model and mode, we divide mean total tokens by the target-only mean to obtain the context-to-target cost ratio. Provider-specific token accounting defines these measurements; the within-model ratios compare policies under the same accounting convention.

Paired cost estimates use targets with token records for every controller and policy in the corresponding mode. The Direct cost sets contain 1,073 ACDC and 3,218 M\&Ms targets from 50 and 136 patients, respectively. The Interactive cost sets contain 1,069 and 3,232 targets from 50 and 136 patients. We average within patients, weight patients equally and apply the paired bootstrap described above. These target sets apply to resource estimates; segmentation results retain the cohorts in Table~\ref{tab:main}.

Tool requests count completed controller-to-tool exchanges, including requests that do not produce an accepted action. MRI views and decoder edits count accepted observations and mask updates. Session duration is the recorded elapsed time under the deployed service and concurrency settings. Appendix~\ref{app:cost} reports all policies, usage coverage and archived transport attempts separately. MedSAM-Agent has no comparable terminal token record in this study.

\section{Results}
\begin{table*}[t]\centering
\caption{\textbf{Effects of evidence access.} A reports paired Dice differences for \ModelSol{} with 95\% patient-bootstrap intervals. We report raw \(p\) and Holm-adjusted \(p_{\mathrm H}\) values for the three prespecified comparisons per cohort. B reports the percentage of each controller's target-only gap to \ModelSol{} recovered by context.}\label{tab:paired}
\small\setlength{\tabcolsep}{4pt}
\noindent\makebox[\linewidth][l]{\textbf{A}\enspace Paired Dice differences for \ModelSol{}}\par
{\setlength{\tabcolsep}{1.9pt}\begin{tabular*}{\linewidth}{@{\extracolsep{\fill}}llrlrr@{\hspace{10pt}}rlrr@{}}\toprule
 & & \multicolumn{4}{c}{ACDC} & \multicolumn{4}{c}{M\&Ms}\\
\cmidrule(lr){3-6}\cmidrule(lr){7-10}
Mode & Comparison & \DiceChange{} & \multicolumn{1}{c}{95\% CI} & \multicolumn{1}{c}{\(p\)} & \multicolumn{1}{c}{\(p_{\mathrm H}\)} & \DiceChange{} & \multicolumn{1}{c}{95\% CI} & \multicolumn{1}{c}{\(p\)} & \multicolumn{1}{c}{\(p_{\mathrm H}\)}\\\midrule
Direct & Sequential minus target & \Num{+0.042} & \CI{+0.029}{+0.054} & 0.00005 & 0.00015 & \Num{+0.051} & \CI{+0.043}{+0.059}  & 0.00005 & 0.00015\\
 & Fixed minus target & \Num{+0.060} & \CI{+0.047}{+0.074} & \textemdash & \textemdash & \Num{+0.096} & \CI{+0.085}{+0.108}  & \textemdash & \textemdash\\
 & Sequential minus precommitted & \Num{-0.005} & \CI{-0.014}{+0.003} & \textemdash & \textemdash & \Num{-0.007} & \CI{-0.015}{+0.000}  & \textemdash & \textemdash\\
 & Indexed minus sequential & \Num{+0.000} & \CI{-0.008}{+0.009} & \textemdash & \textemdash & \Num{+0.005} & \CI{-0.003}{+0.012}  & \textemdash & \textemdash\\
\midrule
Interactive & Active minus fixed & \Num{+0.005} & \CI{-0.005}{+0.014} & 0.32428 & 0.32428 & \Num{-0.017} & \CI{-0.027}{-0.007}  & 0.00185 & 0.00185\\
 & Active minus MedSAM-Agent & \Num{+0.332} & \CI{+0.276}{+0.387} & 0.00005 & 0.00015 & \Num{+0.184} & \CI{+0.162}{+0.207}  & 0.00005 & 0.00015\\
\bottomrule\end{tabular*}
}\par\vspace{5pt}
\noindent\makebox[\linewidth][l]{\textbf{B}\enspace Gap closure in Direct segmentation (\%)}\par
\begin{tabular*}{\linewidth}{@{\extracolsep{\fill}}l*{4}{r@{\hspace{.3em}}l}@{}}\toprule
 & \multicolumn{4}{c}{\ModelHy{}} & \multicolumn{4}{c}{\ModelLuna{}}\\
\cmidrule(lr){2-5}\cmidrule(l){6-9}
Direct evidence policy & \multicolumn{2}{c}{ACDC} & \multicolumn{2}{c}{M\&Ms} & \multicolumn{2}{c}{ACDC} & \multicolumn{2}{c}{M\&Ms}\\\midrule
D1 Fixed zoom + opposite phase & \Num{21.2} & \CI{17.7}{24.6} & \Num{26.3} & \CI{24.0}{28.5} & \Num{28.3} & \CI{22.2}{33.9} & \Num{17.4} & \CI{12.9}{21.8} \\
D2 Precommit two views & \Num{17.9} & \CI{14.8}{21.0} & \Num{20.6} & \CI{18.4}{22.7} & \Num{6.9} & \CI{1.3}{12.3} & \Num{1.1} & \CI{-2.0}{4.2} \\
D3 Sequential choice & \Num{23.0} & \CI{19.2}{26.9} & \Num{24.4} & \CI{22.1}{26.6} & \Num{27.1} & \CI{21.9}{32.0} & \Num{15.2} & \CI{11.6}{18.7} \\
D4 Sequential + indexed replay & \Num{20.7} & \CI{17.0}{24.4} & \Num{22.9} & \CI{20.8}{25.0} & \Num{29.8} & \CI{25.4}{34.1} & \Num{17.0} & \CI{13.3}{20.5} \\
\bottomrule\end{tabular*}

\end{table*}

\begin{figure*}[t]\centering
\includegraphics[width=.99\linewidth]{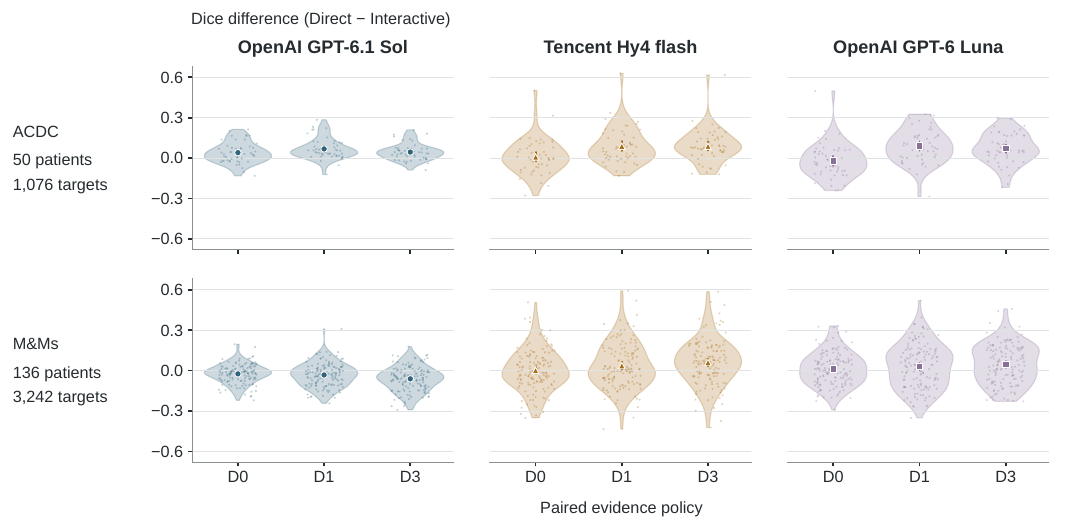}
\caption{\textbf{Direct versus Interactive on matched patients.} Violins and faint dots show patient distributions of the Dice difference. Large markers and short lines give means and paired 95\% patient-bootstrap intervals. D0 pairs with target-only, D1 with fixed, and D3 with active viewing. Positive values favor Direct.}\label{fig:cross}
\end{figure*}

\begin{table*}[t]\centering
\caption{\textbf{First and submitted masks under active Interactive viewing.} First Dice and the change after review are patient means. The remaining columns count targets with repeated edits, higher Dice or lower Dice.}\label{tab:review}
\small\setlength{\tabcolsep}{3pt}\begin{tabular*}{\linewidth}{@{\extracolsep{\fill}}lrrrrrrrrrr@{}}\toprule
 & \multicolumn{5}{c}{ACDC (1,076 targets)} & \multicolumn{5}{c}{M\&Ms (3,242 targets)} \\
\cmidrule(lr){2-6}\cmidrule(l){7-11}
Controller & First Dice & \DiceChange{} & \(\geq 2\) edits & Higher & Lower & First Dice & \DiceChange{} & \(\geq 2\) edits & Higher & Lower \\\midrule
OpenAI GPT-6.1 Sol & 0.675 & \Num{+0.012} & 135 & 77 & 26 & 0.613 & \Num{+0.018} & 529 & 237 & 89 \\
Tencent Hy4 flash & 0.168 & \Num{+0.059} & 631 & 337 & 117 & 0.199 & \Num{+0.002} & 87 & 31 & 8 \\
OpenAI GPT-6 Luna & 0.225 & \Num{+0.070} & 545 & 307 & 92 & 0.175 & \Num{+0.015} & 664 & 249 & 72 \\
MedSAM-Agent & 0.342 & \Num{+0.013} & 95 & 53 & 16 & 0.439 & \Num{+0.008} & 247 & 94 & 18 \\
\bottomrule\end{tabular*}

\end{table*}

\begin{figure*}[t]\centering
\includegraphics[width=.99\linewidth]{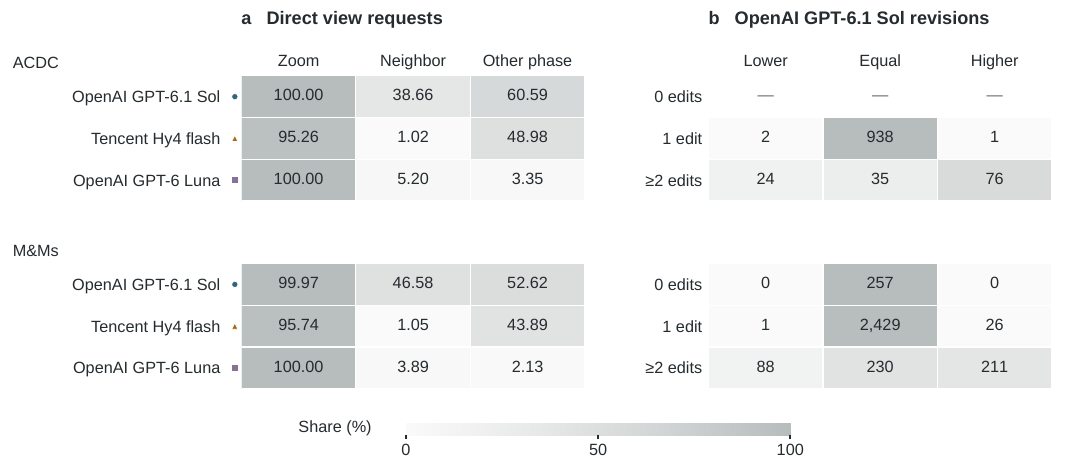}
\caption{\textbf{Evidence acquisition and mask revision.} (a) Cells give the percentage of D3 targets requesting each view. One target can contribute to several columns. (b) Counts of \ModelSol{} active sessions by number of edits and submitted versus first-scored Dice. Shading gives the share within an edit-count row. A dash marks a row with no sessions.}\label{fig:timing}
\end{figure*}

\subsection{Context improves direct tracing}
A fixed zoom and opposite-phase view improved direct Dice for all three controllers on both datasets (Table~\ref{tab:main}). For \ModelSol{}, Dice increased from 0.690 to 0.750 on ACDC and from 0.519 to 0.616 on M\&Ms. The corresponding IoU increased from 0.613 to 0.676 and from 0.457 to 0.553, respectively. Boundary distances decreased on targets with valid, nonempty masks from both policies and the expert. HD95 decreased from 3.78 to 3.04 native pixels on ACDC (975 targets) and from 5.52 to 4.42 on M\&Ms (2,173 targets). We define HD95 as the larger directed 95th-percentile boundary distance and report the mean of patient medians. Overlap scores also include empty and missed cavities, for which a two-sided boundary distance is undefined.

Both lower-scoring controllers recovered part of their target-only Dice deficit relative to \ModelSol{} (Table~\ref{tab:paired}B). Fixed context increased Dice by 0.103 on ACDC and 0.090 on M\&Ms for \ModelHy{}, and by 0.126 and 0.058, respectively, for \ModelLuna{}. Under D4, the fractions of the deficit recovered on ACDC and M\&Ms were 20.7\% and 22.9\% for \ModelHy{}, and 29.8\% and 17.0\% for \ModelLuna{}.

\ModelLuna{} benefited from selecting its second context view after inspecting the first. With the same three image slots, precommitment (D2) closed 6.9\% of the gap on ACDC and 1.1\% on M\&Ms. Sequential choice (D3) closed 27.1\% and 15.2\%, respectively. Relative to D2, D3 increased Dice by \EstCI{+0.090}{0.066}{0.115} on ACDC and \EstCI{+0.047}{0.036}{0.058} on M\&Ms.

For \ModelSol{}, sequential viewing increased Dice by 0.042 on ACDC and 0.051 on M\&Ms relative to the target alone. Relative to precommitment, the paired D3 difference was \EstCI{-0.005}{-0.014}{+0.003} on ACDC and \EstCI{-0.007}{-0.015}{+0.000} on M\&Ms (Table~\ref{tab:paired}A). D4 added \(+0.000\) and \(+0.005\) Dice over D3 on ACDC and M\&Ms, respectively. The model used indexed replay on 0 of 1,076 ACDC targets and 1 of 3,242 M\&Ms targets. Both policies also allowed coordinate-based rereading.

\subsection{Fixed and active views with a shared decoder}
Fixed context improved interactive Dice for all three controllers on both cohorts (Table~\ref{tab:main}). For \ModelSol{}, adding a neighboring slice and the opposite phase increased Dice from 0.649 to 0.682 on ACDC and from 0.543 to 0.648 on M\&Ms. With active selection, the model achieved Dice of 0.687 and 0.631, respectively. Relative to fixed viewing, active selection changed Dice by \EstCI{+0.005}{-0.005}{+0.014} on ACDC. On M\&Ms, the change was \EstCI{-0.017}{-0.027}{-0.007}.

The released MedSAM-Agent provides a trained interactive controller with the same frozen MedSAM2 checkpoint and five-edit budget \cite{agent}. It achieved Dice of 0.355 on ACDC and 0.447 on M\&Ms. Under active viewing, \ModelSol{} exceeded these scores by \EstCI{0.332}{0.276}{0.387} and \EstCI{0.184}{0.162}{0.207}, respectively (Tables~\ref{tab:main} and~\ref{tab:paired}). \ModelHy{} and \ModelLuna{} achieved lower Dice than MedSAM-Agent on both cohorts. The released controller receives the target and mask feedback, while our active policy also requests two scan views.

\subsection{The cross-mode comparison changes direction by cohort}
Under active viewing, \ModelSol{} achieved higher Dice through direct drawing on ACDC and decoder prompting on M\&Ms (Fig.~\ref{fig:cross}). The cross-mode comparison pairs the same patient, slice, phase and expert mask. Its intersection comprises 50 ACDC patients with 1,076 targets and 136 M\&Ms patients with 3,242 targets. On ACDC, mean Dice was 0.732 in Direct mode and 0.687 in Interactive mode, with a paired difference of \EstCI{+0.045}{0.028}{0.062}. On M\&Ms, the corresponding means were 0.570 and 0.631, with a paired difference of \EstCI{-0.061}{-0.076}{-0.045}. Differences are computed before rounding. This exploratory comparison evaluates the deployed combinations of canvas, available views and output action.

\subsection{Token use depends on the controller and evidence policy}
\begin{table*}[t]\centering
\caption{\textbf{Tokens per target-policy assignment.} Entries are means with equal patient weighting on the cost sets in Section~\ref{sec:cost-method}. Input includes cached tokens; Cached is their percentage of input. Output includes reported reasoning tokens. k denotes thousands.}\label{tab:cost}
\small\setlength{\tabcolsep}{2pt}\begin{tabular*}{\linewidth}{@{\extracolsep{\fill}}llrrrrrr@{}}\toprule
 & & \multicolumn{3}{c}{ACDC} & \multicolumn{3}{c}{M\&Ms} \\
\cmidrule(lr){3-5}\cmidrule(l){6-8}
Controller & Policy & Input (k) & Cached (\%) & Output (k) & Input (k) & Cached (\%) & Output (k) \\
\midrule\multicolumn{8}{l}{\textbf{Direct}} \\
OpenAI GPT-6.1 Sol & D0 Target & 49.0 & 89.2 & 2.3 & 53.1 & 93.4 & 2.6 \\
 & D1 Fixed & 66.7 & 89.9 & 2.2 & 69.0 & 93.6 & 2.5 \\
 & D3 Sequential & 65.0 & 88.9 & 2.1 & 66.1 & 93.4 & 2.4 \\
Tencent Hy4 flash & D0 Target & 28.2 & 54.1 & 6.0 & 30.1 & 54.4 & 6.7 \\
 & D1 Fixed & 44.5 & 64.3 & 8.0 & 45.9 & 63.4 & 8.8 \\
 & D3 Sequential & 46.7 & 65.2 & 8.3 & 48.8 & 64.2 & 9.4 \\
OpenAI GPT-6 Luna & D0 Target & 39.5 & 86.8 & 0.9 & 39.0 & 88.0 & 0.9 \\
 & D1 Fixed & 66.1 & 85.9 & 1.1 & 67.0 & 87.1 & 1.1 \\
 & D3 Sequential & 67.8 & 85.6 & 1.1 & 67.5 & 87.2 & 1.1 \\
\midrule\multicolumn{8}{l}{\textbf{Interactive}} \\
OpenAI GPT-6.1 Sol & Target & 67.2 & 91.1 & 1.3 & 62.0 & 94.5 & 1.3 \\
 & Fixed & 91.4 & 91.2 & 1.4 & 86.4 & 94.2 & 1.3 \\
 & Active & 87.8 & 91.1 & 1.3 & 85.9 & 94.2 & 1.3 \\
Tencent Hy4 flash & Target & 94.8 & 82.2 & 8.0 & 280.8 & 93.2 & 9.6 \\
 & Fixed & 129.8 & 85.5 & 8.9 & 389.2 & 94.1 & 11.5 \\
 & Active & 147.0 & 86.2 & 10.2 & 456.7 & 94.5 & 13.6 \\
OpenAI GPT-6 Luna & Target & 63.4 & 87.2 & 1.0 & 75.6 & 90.2 & 1.1 \\
 & Fixed & 103.1 & 88.3 & 1.2 & 115.7 & 90.5 & 1.3 \\
 & Active & 94.3 & 88.4 & 1.2 & 107.5 & 90.7 & 1.3 \\
\bottomrule\end{tabular*}

\end{table*}

Fixed context increased token use by different amounts across controllers (Table~\ref{tab:cost}). Relative to D0, D1 used 1.34 times the total tokens on ACDC and 1.28 times on M\&Ms for \ModelSol{}. The corresponding ratios were 1.53 and 1.49 for \ModelHy{}, and 1.66 and 1.71 for \ModelLuna{}. Table~\ref{tab:cost-full} provides total-token estimates and patient-bootstrap intervals for every policy.

The same image budget produced different token requirements under precommitment and sequential selection. For \ModelLuna{}, D2 used 97.2 thousand total tokens per target on ACDC and 98.3 thousand on M\&Ms, compared with 68.9 and 68.6 thousand, respectively, under D3. Both policies allowed three MRI views. Token use therefore reflects the controller's complete tool interaction as well as the number of images.

Interactive token use also varied with the number of tool requests. On M\&Ms, active \ModelHy{} averaged 456.7 thousand input tokens and 13.6 thousand output tokens per target, with 29.29 tool requests and 0.09 accepted decoder edits. The corresponding active \ModelSol{} averages were 85.9 thousand input tokens, 1.3 thousand output tokens, 5.44 requests and 1.18 edits (Table~\ref{tab:cost-actions}). Token records and accepted-action counts expose distinct aspects of the deployed interaction.

\begin{figure*}[t]\centering
\includegraphics[width=.99\linewidth]{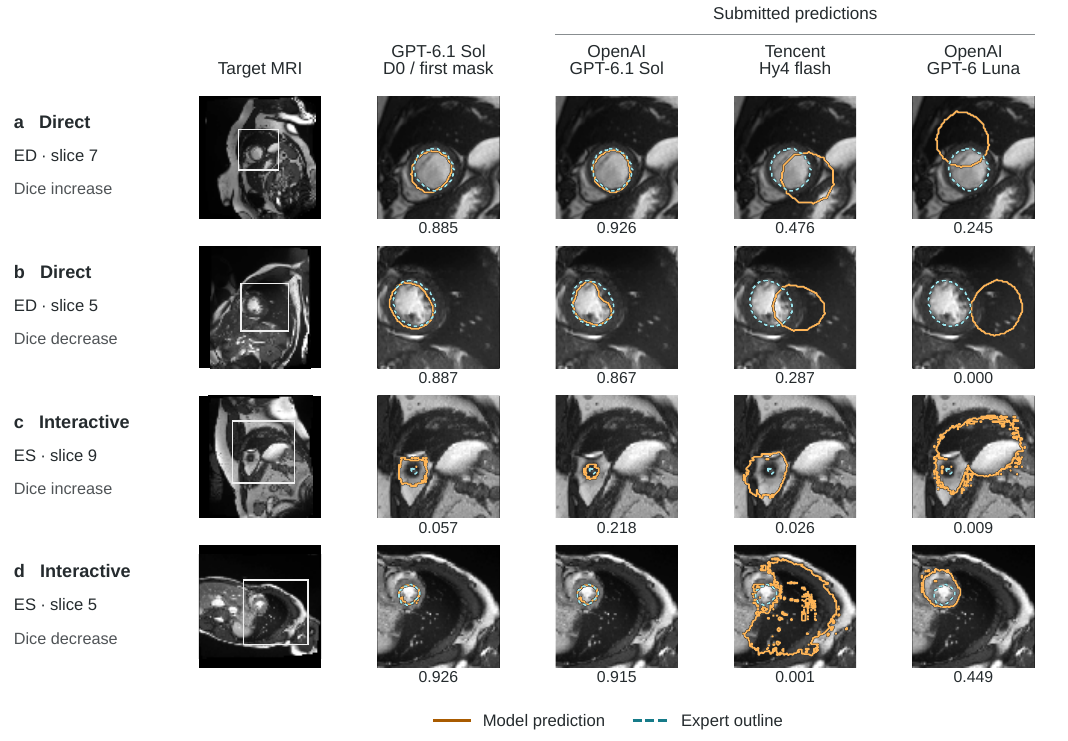}
\caption{\textbf{Three controllers on the same four ACDC targets.} The boxed region is enlarged at the same scale across each row. The three rightmost columns show fixed-context Direct submissions (a,b) or active Interactive submissions (c,d). The comparison column shows \ModelSol{} with the target alone (a,b) or its first decoder mask (c,d). Numbers give Dice against the dashed expert outline. Rows sample gains and losses for \ModelSol{} (Appendix~\ref{app:examples}). \acdcasset}\label{fig:examples}
\end{figure*}

\begin{figure*}[t]\centering
\includegraphics[width=.99\linewidth]{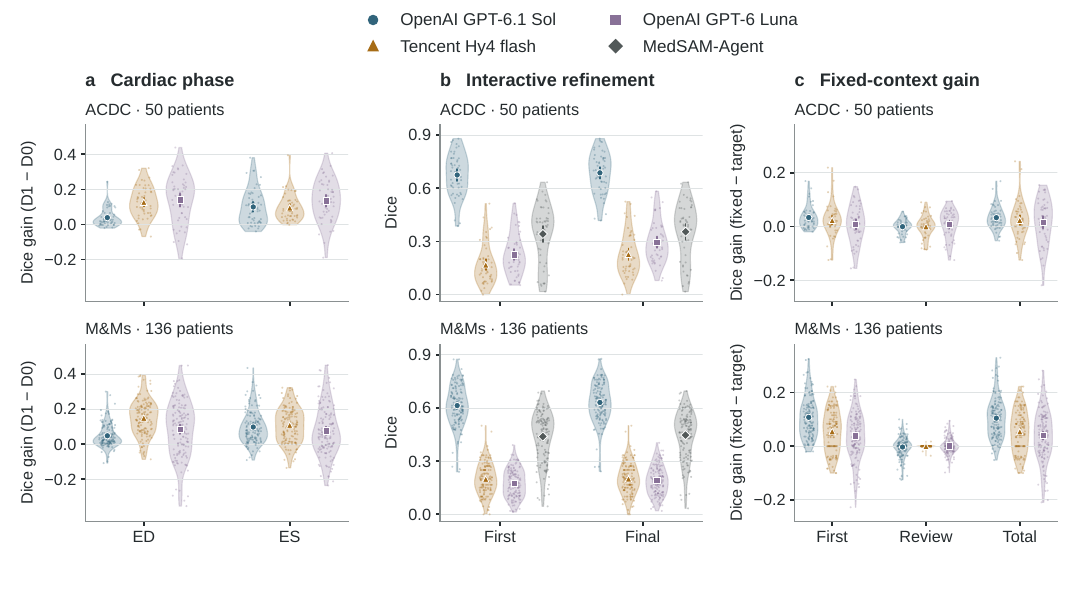}
\caption{\textbf{Where context and refinement change segmentation.} (a) Direct D1-minus-D0 Dice on expert-positive targets. (b) First-scored and submitted Dice under active viewing, including MedSAM-Agent. (c) Fixed-minus-target Interactive gain decomposed into First and Review, which sum to Total. Violins and faint dots show patient distributions. Large markers and short lines give means and pointwise 95\% patient-bootstrap intervals.}\label{fig:mechanism}
\end{figure*}

\section{Evidence use across phases and edits}
\subsection{End systole and end diastole}
Fixed context produced larger direct Dice gains for \ModelSol{} at end systole than at end diastole on visible cavities. All 50 ACDC and 136 M\&Ms patients had expert-positive targets in both phases. The D1-minus-D0 gain was 0.039 at ED and 0.100 at ES on ACDC, and 0.048 and 0.098, respectively, on M\&Ms. The paired ES-minus-ED differences were \EstCI{0.061}{0.033}{0.091} on ACDC and \EstCI{0.050}{0.032}{0.068} on M\&Ms. Restricting the comparison to visible cavities excludes credit from two empty masks. Cavity size affects the overlap penalty for a given boundary displacement, while contraction changes image appearance. D1 measures the joint effect of zoom and opposite-phase context.

The three controllers selected different types of evidence under the same D3 budget (Fig.~\ref{fig:timing}a). \ModelSol{} requested the opposite phase on 60.59\% of ACDC targets and 52.62\% of M\&Ms targets. \ModelLuna{} requested it on 3.35\% and 2.13\%, respectively. For \ModelHy{}, opposite-phase requests occurred on 48.98\% of ACDC targets and 43.89\% of M\&Ms targets; neighboring-slice requests occurred on 1.02\% and 1.05\%, respectively. These frequencies describe each controller's target-dependent selection. Isolating the causal effect of a view requires varying its availability independently.

Phase sensitivity varied across controllers (Fig.~\ref{fig:mechanism}a). For \ModelHy{}, direct context helped more at ED. The ES-minus-ED differences were \EstCI{-0.032}{-0.056}{-0.006} on ACDC and \EstCI{-0.041}{-0.062}{-0.018} on M\&Ms. For \ModelLuna{}, the differences were \EstCI{-0.004}{-0.039}{0.030} on ACDC and \EstCI{-0.010}{-0.034}{0.015} on M\&Ms. Thus, the larger end-systolic benefit observed for \ModelSol{} depended on the controller.

\subsection{Initialization, review and stopping}
The first mask accounted for most of the submitted mean Dice for \ModelSol{} under active viewing. Its first-mask Dice was 0.675 on ACDC and 0.613 on M\&Ms, and review added 0.012 and 0.018, respectively, to the patient means. On ACDC, the corresponding review gains were 0.059 for \ModelHy{} and 0.070 for \ModelLuna{} (Table~\ref{tab:review}).

\ModelSol{} acquired both context views before placing the first box in every active session that included an edit. Among its 4,318 sessions, 1,076 on ACDC and 2,985 on M\&Ms included an edit. The remaining 257 sessions, all on M\&Ms, submitted the initial empty mask. Subsequent edits used the current candidate mask and the views already acquired. Across all sessions, submitted Dice was higher than first-scored Dice on 314 targets, lower on 115 and equal on 3,889. The controller selected an earlier mask version on 11 ACDC targets and 46 M\&Ms targets.

Fixed context improved the initial masks for \ModelSol{} (Fig.~\ref{fig:mechanism}c). Relative to target-only viewing, the first-score gain on ACDC was \EstCI{0.033}{0.023}{0.045}. On M\&Ms, it was \EstCI{0.108}{0.095}{0.120}. The corresponding change in review gain on ACDC was \EstCI{-0.001}{-0.008}{0.006}. On M\&Ms, it was \EstCI{-0.003}{-0.009}{0.003}. For each patient, these initialization and review components sum to the fixed-minus-target gain in submitted Dice. Figure~\ref{fig:mechanism}b compares the first and submitted score distributions for each controller, including MedSAM-Agent.

All three controllers included the entire 21-pixel end-systolic cavity in Fig.~\ref{fig:examples}c, but differed in the amount of surrounding tissue included. During review, \ModelSol{} reduced its predicted mask from 714 to 172 pixels. The submitted masks from \ModelHy{} and \ModelLuna{} covered 1,583 and 4,918 pixels, respectively. On the Direct target in panel b, the 1,397-pixel mask predicted by \ModelLuna{} had no overlap with the cavity.

\section{Discussion}
Access to prescribed context produced the most consistent improvement across the tested controllers, whereas the additional value of selecting that context depended on the controller. For \ModelSol{}, the fixed Direct policy achieved higher Dice than sequential selection on both cohorts. The paired intervals for D3--D2 and D4--D3 spanned zero on both cohorts (Table~\ref{tab:paired}), and recorded indexed replay was confined to a single M\&Ms target. \ModelLuna{}, in contrast, achieved higher direct Dice with sequential choice than with precommitment. In Interactive mode, active selection was below fixed viewing on M\&Ms, while the ACDC interval spanned zero. The experiments therefore separate the benefit of evidence availability from the controller-dependent benefit of choosing subsequent observations.

For \ModelSol{}, most of the observed Interactive context gain appeared in the first mask. The paired increase in first-mask Dice accounted for approximately the fixed-context increase in submitted Dice, while the intervals for the change in review gain spanned zero. Equation~\eqref{eq:decomposition} relates these quantities through an exact identity. The action records also show that both contextual views preceded the first box in every edited active session. Together, the records and scores identify initialization as the stage where this controller gained most from context, with subsequent review making a smaller contribution.

The view budget controls image access, while token records measure the realized cost of the interaction. Direct D1--D4 permit the same three MRI observations, yet their token requirements differ with the controller and request protocol. Section~\ref{sec:cost-method} and Tables~\ref{tab:cost} and~\ref{tab:cost-full} distinguish those resource measurements from the image-slot constraints. The central comparison is segmentation quality under specified evidence-access rules, supplemented by the recorded tokens, tool requests and elapsed time for each deployed policy.

The fixed Direct pair changes display scale and cardiac phase together. A comparison that holds zoom and image count fixed and replaces the opposite-phase image with the repeated target or a mismatched slice would isolate the contribution of anatomical correspondence. Same-index images at the opposite phase provide unregistered context because tissue can move through the plane. For \ModelHy{}, fixed context improved direct Dice more at ED than at ES, showing that phase sensitivity also depended on the controller. A factorial view ablation would separate the contributions of magnification, neighboring anatomy and phase context.

The cross-mode reversal for \ModelSol{} shows that the relative performance of drawing and prompting depends on the evaluated cohort. These deployed systems also differ in display resolution, available views and output representation. Matching the displays and views would separate the effect of contour representation from these other design choices.

The reported effects apply to the LV blood pool at two annotated phases in the complete ACDC and open M\&Ms test cohorts. Patient bootstrap intervals quantify sampling variability conditional on this first deployment; they exclude service drift across deployments and the interim choice of reporting unit. Evaluating other structures and intermediate cine phases would establish the scope beyond the present task.

We extended the separate Qwen3.5-0.8B \cite{qwen} evaluation from 126 to all 186 patients. Across 4,318 targets, the model returned 0 valid submissions in 21,590 Direct assignments and 177 in 12,954 Interactive assignments. We used greedy decoding with up to 16 actions per assignment and 768 new tokens per action. Of 331 Interactive assignments with a decoder edit, 154 ended without a valid submission.

\section{Conclusion}
MSH evaluates cardiac segmentation with a fixed prediction target and a limited budget for acquiring slice--phase evidence. Contextual observations can come from neighboring slices or another cardiac phase, while the predicted LV mask remains on the assigned plane. MSH lets frozen controllers draw contours directly or prompt a frozen decoder and review its masks. Prescribed context improved both modes for all three general-purpose controllers on the matched ACDC and M\&Ms cohorts; the additional value of sequential choice and indexed replay was less consistent. For \ModelSol{}, the action records and exact first-mask/review accounting locate most of the observed Interactive context gain before subsequent revision. The study distinguishes evidence availability, evidence selection and evidence use without task-specific model fine-tuning.


\clearpage
\twocolumn
\begingroup\small
\bibliographystyle{IEEEtran}
\bibliography{references}

@article{acdc,
  author={Bernard, Olivier and Lalande, Alain and Zotti, Clement and Cervenansky, Frederick and others},
  title={Deep Learning Techniques for Automatic {MRI} Cardiac Multi-Structures Segmentation and Diagnosis: Is the Problem Solved?},
  journal={IEEE Transactions on Medical Imaging}, volume={37}, number={11}, pages={2514--2525}, year={2018},
  doi={10.1109/TMI.2018.2837502}, url={https://doi.org/10.1109/TMI.2018.2837502}
}

@article{mnms,
  author={Campello, Victor M. and Gkontra, Polyxeni and Izquierdo, Cristian and others},
  title={Multi-Centre, Multi-Vendor and Multi-Disease Cardiac Segmentation: The {M\&Ms} Challenge},
  journal={IEEE Transactions on Medical Imaging}, volume={40}, number={12}, pages={3543--3554}, year={2021},
  doi={10.1109/TMI.2021.3090082}, url={https://doi.org/10.1109/TMI.2021.3090082}
}

@inproceedings{qin,
  author={Qin, Chen and Bai, Wenjia and Schlemper, Jo and Petersen, Steffen E. and Piechnik, Stefan K. and Neubauer, Stefan and Rueckert, Daniel},
  title={Joint Learning of Motion Estimation and Segmentation for Cardiac {MR} Image Sequences},
  booktitle={Medical Image Computing and Computer Assisted Intervention (MICCAI)}, pages={472--480}, year={2018},
  doi={10.1007/978-3-030-00934-2_53}, url={https://arxiv.org/abs/1806.04066}
}

@inproceedings{ye,
  author={Ye, Meng and Xin, Bingyu and Axel, Leon and Metaxas, Dimitris},
  title={Continuous Spatio-Temporal Memory Networks for {4D} Cardiac Cine {MRI} Segmentation},
  booktitle={IEEE/CVF Winter Conference on Applications of Computer Vision (WACV)}, pages={9514--9524}, year={2025},
  url={https://arxiv.org/abs/2410.23191}
}

@inproceedings{universeg,
  author={Butoi, Victor Ion and Gonzalez Ortiz, Jose Javier and Ma, Tianyu and Sabuncu, Mert R. and Guttag, John and Dalca, Adrian V.},
  title={{UniverSeg}: Universal Medical Image Segmentation},
  booktitle={IEEE/CVF International Conference on Computer Vision (ICCV)}, pages={21438--21451}, year={2023}, url={https://arxiv.org/abs/2304.06131}
}

@inproceedings{polyformer,
  author={Liu, Jiang and Ding, Hui and Cai, Zhaowei and Zhang, Yuting and Satzoda, Ravi Kumar and Mahadevan, Vijay and Manmatha, R.},
  title={{PolyFormer}: Referring Image Segmentation as Sequential Polygon Generation},
  booktitle={IEEE/CVF Conference on Computer Vision and Pattern Recognition (CVPR)}, pages={18653--18663}, year={2023}, url={https://arxiv.org/abs/2302.07387}
}

@inproceedings{lisa,
  author={Lai, Xin and Tian, Zhuotao and Chen, Yukang and Li, Yanwei and Yuan, Yuhui and Liu, Shu and Jia, Jiaya},
  title={{LISA}: Reasoning Segmentation via Large Language Model},
  booktitle={IEEE/CVF Conference on Computer Vision and Pattern Recognition (CVPR)}, pages={9579--9589}, year={2024}, url={https://arxiv.org/abs/2308.00692}
}

@inproceedings{medsight,
  author={Chang, Aofei and Huang, Le and Boyd, Alex James and Bhatia, Parminder and Kass-Hout, Taha and Ma, Fenglong and Xiao, Cao},
  title={{MedSIGHT}: Towards Grounded Visual Comprehension in Medical Large Vision-Language Models},
  booktitle={International Conference on Machine Learning (ICML)}, series={Proceedings of Machine Learning Research}, volume={306}, pages={12718--12737}, year={2026},
  url={https://proceedings.mlr.press/v306/chang26b.html}
}

@article{radcontour,
  author={Hamdi, Abdullah and Hinojosa, Carlos}, title={{RadContour}: Can Frozen Multimodal {LLMs} Segment {3D} Medical Images?},
  journal={arXiv:2611.36109}, year={2026}, url={https://arxiv.org/abs/2611.36109}
}

@inproceedings{vstar,
  author={Wu, Penghao and Xie, Saining}, title={{V*}: Guided Visual Search as a Core Mechanism in Multimodal {LLMs}},
  booktitle={IEEE/CVF Conference on Computer Vision and Pattern Recognition (CVPR)}, pages={13084--13094}, year={2024}, url={https://arxiv.org/abs/2312.14135}
}

@article{vista,
  author={Han, Qiushi and Hu, Keya and Qiu, Linlu and Wu, Cathy and He, Kaiming}, title={{VISTA}: A Visual Harness for Reasoning in an Interactive World},
  journal={arXiv:2610.02200}, year={2026}, url={https://arxiv.org/abs/2610.02200}
}

@inproceedings{ritm,
  author={Sofiiuk, Konstantin and Petrov, Ilya A. and Konushin, Anton}, title={Reviving Iterative Training with Mask Guidance for Interactive Segmentation},
  booktitle={IEEE International Conference on Image Processing (ICIP)}, year={2022}, pages={3141--3145}, url={https://arxiv.org/abs/2102.06583}
}

@article{tune,
  author={Huang, Qiming and Dong, Hanze and Zhang, Jipeng and Shou, Mike Zheng and Xu, Xinxing and Wei, Furu},
  title={Harnessing Medical Visual-Language Models with Agentic Evidence Management}, journal={arXiv:2611.25840}, year={2026}, url={https://arxiv.org/abs/2611.25840}
}

@misc{gptsol,
  author={{OpenAI}}, title={{GPT-6.1 Sol}: Model Documentation}, year={2026}, url={https://developers.openai.com/api/docs/models/gpt-6.1-sol}
}

@misc{hy4,
  author={{Tencent}}, title={{Hy4 flash}: Model Card}, year={2026}, url={https://huggingface.co/tencent/Hy4-flash}
}

@misc{gptluna,
  author={{OpenAI}}, title={{GPT-6 Luna}: Model Documentation}, year={2026}, url={https://developers.openai.com/api/docs/models/gpt-6-luna}
}

@misc{qwen,
  author={{Qwen Team}}, title={{Qwen3.5-0.8B}: Model Card}, year={2026}, url={https://huggingface.co/Qwen/Qwen3.5-0.8B}
}

@article{nnunet,
  author={Isensee, Fabian and Jaeger, Paul F. and Kohl, Simon A. A. and Petersen, Jens and Maier-Hein, Klaus H.},
  title={{nnU-Net}: A Self-Configuring Method for Deep Learning-Based Biomedical Image Segmentation}, journal={Nature Methods}, volume={18}, pages={203--211}, year={2021},
  doi={10.1038/s41592-020-01008-z}, url={https://doi.org/10.1038/s41592-020-01008-z}
}

@inproceedings{sam,
  author={Kirillov, Alexander and Mintun, Eric and Ravi, Nikhila and others}, title={Segment Anything},
  booktitle={IEEE/CVF International Conference on Computer Vision (ICCV)}, pages={4015--4026}, year={2023}, url={https://arxiv.org/abs/2304.02643}
}

@inproceedings{sam2,
  author={Ravi, Nikhila and Gabeur, Valentin and Hu, Yuan-Ting and others}, title={{SAM 2}: Segment Anything in Images and Videos},
  booktitle={International Conference on Learning Representations (ICLR)}, year={2025}, url={https://arxiv.org/abs/2408.00714}
}

@article{medsam,
  author={Ma, Jun and He, Yuting and Li, Feifei and Han, Lin and You, Chenyu and Wang, Bo}, title={Segment Anything in Medical Images},
  journal={Nature Communications}, volume={15}, pages={654}, year={2024}, doi={10.1038/s41467-024-44824-z}, url={https://doi.org/10.1038/s41467-024-44824-z}
}

@misc{lite,
  author={{Bowang Lab}}, title={{LiteMedSAM}: Official Lightweight {MedSAM} Implementation}, year={2024}, url={https://github.com/bowang-lab/MedSAM/tree/LiteMedSAM}
}

@article{medsam2,
  author={Ma, Jun and Yang, Zongxin and Kim, Sumin and Chen, Bihui and Baharoon, Mohammed and Fallahpour, Adibvafa and Asakereh, Reza and Lyu, Hongwei and Wang, Bo},
  title={{MedSAM2}: Segment Anything in {3D} Medical Images and Videos}, journal={arXiv:2504.03600}, year={2025}, url={https://arxiv.org/abs/2504.03600}
}

@article{agent,
  author={Liu, Shengyuan and Bao, Liuxin and Yang, Qi and Geng, Wanting and Zheng, Boyun and Li, Chenxin and Chen, Wenting and Peng, Houwen and Yuan, Yixuan},
  title={{MedSAM-Agent}: Empowering Interactive Medical Image Segmentation with Multi-turn Agentic Reinforcement Learning},
  journal={arXiv:2602.03320}, year={2026}, url={https://arxiv.org/abs/2602.03320}
}

@article{bai,
  author={Bai, Wenjia and Sinclair, Matthew and Tarroni, Giacomo and Oktay, Ozan and others},
  title={Automated Cardiovascular Magnetic Resonance Image Analysis with Fully Convolutional Networks},
  journal={Journal of Cardiovascular Magnetic Resonance}, volume={20}, number={1}, pages={65}, year={2018},
  doi={10.1186/s12968-018-0471-x}, url={https://doi.org/10.1186/s12968-018-0471-x}
}

@article{ruijsink,
  author={Ruijsink, Bram and Puyol-Ant{\'o}n, Esther and Oksuz, Ilkay and Sinclair, Matthew and others},
  title={Fully Automated, Quality-Controlled Cardiac Analysis From {CMR}: Validation and Large-Scale Application to Characterize Cardiac Function},
  journal={JACC: Cardiovascular Imaging}, volume={13}, number={3}, pages={684--695}, year={2020},
  doi={10.1016/j.jcmg.2019.05.030}, url={https://doi.org/10.1016/j.jcmg.2019.05.030}
}

@article{chenreview,
  author={Chen, Chen and Qin, Chen and Qiu, Huaqi and Tarroni, Giacomo and Duan, Jinming and Bai, Wenjia and Rueckert, Daniel},
  title={Deep Learning for Cardiac Image Segmentation: A Review},
  journal={Frontiers in Cardiovascular Medicine}, volume={7}, pages={25}, year={2020},
  doi={10.3389/fcvm.2020.00025}, url={https://doi.org/10.3389/fcvm.2020.00025}
}

@article{biomedclip,
  author={Zhang, Sheng and Xu, Yanbo and Usuyama, Naoto and Xu, Hanwen and others},
  title={{BiomedCLIP}: A Multimodal Biomedical Foundation Model Pretrained from Fifteen Million Scientific Image-Text Pairs},
  journal={arXiv:2303.00915}, year={2023}, url={https://arxiv.org/abs/2303.00915}
}

@inproceedings{llavamed,
  author={Li, Chunyuan and Wong, Cliff and Zhang, Sheng and Usuyama, Naoto and Liu, Haotian and Yang, Jianwei and Naumann, Tristan and Poon, Hoifung and Gao, Jianfeng},
  title={{LLaVA-Med}: Training a Large Language-and-Vision Assistant for Biomedicine in One Day},
  booktitle={Advances in Neural Information Processing Systems}, volume={36}, year={2023},
  url={https://proceedings.neurips.cc/paper_files/paper/2023/hash/5abcdf8ecdcacba028c6662789194572-Abstract-Datasets_and_Benchmarks.html}
}

@inproceedings{medflamingo,
  author={Moor, Michael and Huang, Qian and Wu, Shirley and Yasunaga, Michihiro and Dalmia, Yash and Leskovec, Jure and Zakka, Cyril and Reis, Eduardo Pontes and Rajpurkar, Pranav},
  title={{Med-Flamingo}: A Multimodal Medical Few-shot Learner},
  booktitle={Proceedings of the 3rd Machine Learning for Health Symposium}, series={Proceedings of Machine Learning Research}, volume={225}, pages={353--367}, year={2023},
  url={https://proceedings.mlr.press/v225/moor23a.html}
}

@article{biomedparse,
  author={Zhao, Theodore and Gu, Yu and Yang, Jianwei and others},
  title={A Foundation Model for Joint Segmentation, Detection and Recognition of Biomedical Objects across Nine Modalities},
  journal={Nature Methods}, volume={22}, pages={166--176}, year={2025},
  doi={10.1038/s41592-024-02499-w}, url={https://doi.org/10.1038/s41592-024-02499-w}
}

@inproceedings{glamm,
  author={Rasheed, Hanoona and Maaz, Muhammad and Shaji, Sahal and Shaker, Abdelrahman and Khan, Salman and Cholakkal, Hisham and Anwer, Rao M. and Xing, Eric and Yang, Ming-Hsuan and Khan, Fahad S.},
  title={{GLaMM}: Pixel Grounding Large Multimodal Model},
  booktitle={IEEE/CVF Conference on Computer Vision and Pattern Recognition (CVPR)}, pages={13009--13018}, year={2024},
  url={https://openaccess.thecvf.com/content/CVPR2024/html/Rasheed_GLaMM_Pixel_Grounding_Large_Multimodal_Model_CVPR_2024_paper.html}
}

@inproceedings{pixellm,
  author={Ren, Zhongwei and Huang, Zhicheng and Wei, Yunchao and Zhao, Yao and Fu, Dongmei and Feng, Jiashi and Jin, Xiaojie},
  title={{PixelLM}: Pixel Reasoning with Large Multimodal Model},
  booktitle={IEEE/CVF Conference on Computer Vision and Pattern Recognition (CVPR)}, pages={26374--26383}, year={2024},
  url={https://openaccess.thecvf.com/content/CVPR2024/html/Ren_PixelLM_Pixel_Reasoning_with_Large_Multimodal_Model_CVPR_2024_paper.html}
}

@article{sa2va,
  author={Yuan, Haobo and Li, Xiangtai and Zhang, Tao and Huang, Zilong and Xu, Shilin and Ji, Shunping and Tong, Yunhai and Qi, Lu and Feng, Jiashi and Yang, Ming-Hsuan},
  title={{Sa2VA}: Marrying {SAM2} with {LLaVA} for Dense Grounded Understanding of Images and Videos},
  journal={arXiv:2501.04001}, year={2025}, url={https://arxiv.org/abs/2501.04001}
}

@inproceedings{react,
  author={Yao, Shunyu and Zhao, Jeffrey and Yu, Dian and Du, Nan and Shafran, Izhak and Narasimhan, Karthik and Cao, Yuan},
  title={{ReAct}: Synergizing Reasoning and Acting in Language Models},
  booktitle={International Conference on Learning Representations (ICLR)}, year={2023}, url={https://arxiv.org/abs/2210.03629}
}

@inproceedings{visprog,
  author={Gupta, Tanmay and Kembhavi, Aniruddha},
  title={Visual Programming: Compositional Visual Reasoning Without Training},
  booktitle={IEEE/CVF Conference on Computer Vision and Pattern Recognition (CVPR)}, pages={14953--14962}, year={2023},
  url={https://openaccess.thecvf.com/content/CVPR2023/html/Gupta_Visual_Programming_Compositional_Visual_Reasoning_Without_Training_CVPR_2023_paper.html}
}

@inproceedings{vipergpt,
  author={Sur{\'i}s, D{\'i}dac and Menon, Sachit and Vondrick, Carl},
  title={{ViperGPT}: Visual Inference via {Python} Execution for Reasoning},
  booktitle={IEEE/CVF International Conference on Computer Vision (ICCV)}, pages={11888--11898}, year={2023},
  url={https://openaccess.thecvf.com/content/ICCV2023/papers/Suris_ViperGPT_Visual_Inference_via_Python_Execution_for_Reasoning_ICCV_2023_paper.pdf}
}

@article{mmreact,
  author={Yang, Zhengyuan and Li, Linjie and Wang, Jianfeng and Lin, Kevin and Azarnasab, Ehsan and Ahmed, Faisal and Liu, Zicheng and Liu, Ce and Zeng, Michael and Wang, Lijuan},
  title={{MM-REACT}: Prompting {ChatGPT} for Multimodal Reasoning and Action},
  journal={arXiv:2303.11381}, year={2023}, url={https://arxiv.org/abs/2303.11381}
}

@inproceedings{visualcot,
  author={Shao, Hao and Qian, Shengju and Xiao, Han and Song, Guanglu and Zong, Zhuofan and Wang, Letian and Liu, Yu and Li, Hongsheng},
  title={Visual {CoT}: Advancing Multi-Modal Language Models with a Comprehensive Dataset and Benchmark for Chain-of-Thought Reasoning},
  booktitle={Advances in Neural Information Processing Systems}, volume={37}, year={2024},
  url={https://proceedings.neurips.cc/paper_files/paper/2024/hash/0ff38d72a2e0aa6dbe42de83a17b2223-Abstract-Datasets_and_Benchmarks_Track.html}
}

@inproceedings{sketchpad,
  author={Hu, Yushi and Shi, Weijia and Fu, Xingyu and Roth, Dan and Ostendorf, Mari and Zettlemoyer, Luke and Smith, Noah A. and Krishna, Ranjay},
  title={Visual Sketchpad: Sketching as a Visual Chain of Thought for Multimodal Language Models},
  booktitle={Advances in Neural Information Processing Systems}, volume={37}, year={2024},
  url={https://proceedings.neurips.cc/paper_files/paper/2024/hash/fb82011040977c7712409fbdb5456647-Abstract-Conference.html}
}

@inproceedings{dios,
  author={Xu, Ning and Price, Brian and Cohen, Scott and Yang, Jimei and Huang, Thomas},
  title={Deep Interactive Object Selection},
  booktitle={IEEE Conference on Computer Vision and Pattern Recognition (CVPR)}, year={2016}, url={https://arxiv.org/abs/1603.04042}
}

@article{fbrs,
  author={Sofiiuk, Konstantin and Petrov, Ilia and Barinova, Olga and Konushin, Anton},
  title={{f-BRS}: Rethinking Backpropagating Refinement for Interactive Segmentation},
  journal={arXiv:2001.10331}, year={2020}, url={https://arxiv.org/abs/2001.10331}
}

@inproceedings{focalclick,
  author={Chen, Xi and Zhao, Zhiyan and Zhang, Yilei and Duan, Manni and Qi, Donglian and Zhao, Hengshuang},
  title={{FocalClick}: Towards Practical Interactive Image Segmentation},
  booktitle={IEEE/CVF Conference on Computer Vision and Pattern Recognition (CVPR)}, pages={1300--1309}, year={2022}, url={https://arxiv.org/abs/2204.02574}
}

@inproceedings{simpleclick,
  author={Liu, Qin and Xu, Zhenlin and Bertasius, Gedas and Niethammer, Marc},
  title={{SimpleClick}: Interactive Image Segmentation with Simple Vision Transformers},
  booktitle={IEEE/CVF International Conference on Computer Vision (ICCV)}, pages={22290--22300}, year={2023},
  url={https://openaccess.thecvf.com/content/ICCV2023/html/Liu_SimpleClick_Interactive_Image_Segmentation_with_Simple_Vision_Transformers_ICCV_2023_paper.html}
}

@inproceedings{unet,
  author={Ronneberger, Olaf and Fischer, Philipp and Brox, Thomas},
  title={{U-Net}: Convolutional Networks for Biomedical Image Segmentation},
  booktitle={Medical Image Computing and Computer Assisted Intervention (MICCAI)}, year={2015}, url={https://arxiv.org/abs/1505.04597}
}

@inproceedings{unet3d,
  author={{\c C}i{\c c}ek, {\"O}zg{\"u}n and Abdulkadir, Ahmed and Lienkamp, Soeren S. and Brox, Thomas and Ronneberger, Olaf},
  title={{3D U-Net}: Learning Dense Volumetric Segmentation from Sparse Annotation},
  booktitle={Medical Image Computing and Computer Assisted Intervention (MICCAI)}, year={2016}, url={https://arxiv.org/abs/1606.06650}
}

@article{vnet,
  author={Milletari, Fausto and Navab, Nassir and Ahmadi, Seyed-Ahmad},
  title={{V-Net}: Fully Convolutional Neural Networks for Volumetric Medical Image Segmentation},
  journal={arXiv:1606.04797}, year={2016}, url={https://arxiv.org/abs/1606.04797}
}

@article{transunet,
  author={Chen, Jieneng and Lu, Yongyi and Yu, Qihang and Luo, Xiangde and Adeli, Ehsan and Wang, Yan and Lu, Le and Yuille, Alan L. and Zhou, Yuyin},
  title={{TransUNet}: Transformers Make Strong Encoders for Medical Image Segmentation},
  journal={arXiv:2102.04306}, year={2021}, url={https://arxiv.org/abs/2102.04306}
}

@article{metricsreloaded,
  author={Maier-Hein, Lena and Reinke, Annika and Godau, Patrick and Tizabi, Minu D. and others},
  title={Metrics Reloaded: Recommendations for Image Analysis Validation},
  journal={Nature Methods}, volume={21}, number={2}, pages={195--212}, year={2024},
  doi={10.1038/s41592-023-02151-z}, url={https://doi.org/10.1038/s41592-023-02151-z}
}

@article{taha,
  author={Taha, Abdel Aziz and Hanbury, Allan},
  title={Metrics for Evaluating {3D} Medical Image Segmentation: Analysis, Selection, and Tool},
  journal={BMC Medical Imaging}, volume={15}, pages={29}, year={2015},
  doi={10.1186/s12880-015-0068-x}, url={https://doi.org/10.1186/s12880-015-0068-x}
}

@article{efron,
  author={Efron, B.}, title={Bootstrap Methods: Another Look at the Jackknife},
  journal={The Annals of Statistics}, volume={7}, number={1}, pages={1--26}, year={1979},
  doi={10.1214/aos/1176344552}, url={https://doi.org/10.1214/aos/1176344552}
}

@article{holm,
  author={Holm, Sture}, title={A Simple Sequentially Rejective Multiple Test Procedure},
  journal={Scandinavian Journal of Statistics}, volume={6}, number={2}, pages={65--70}, year={1979},
  url={https://www.jstor.org/stable/4615733}
}

@article{sammed3d,
  author={Wang, Haoyu and Guo, Sizheng and Ye, Jin and Deng, Zhongying and Cheng, Junlong and Li, Tianbin and Chen, Jianpin and Su, Yanzhou and Huang, Ziyan and Shen, Yiqing and Fu, Bin and Zhang, Shaoting and He, Junjun and Qiao, Yu},
  title={{SAM-Med3D}: Towards General-purpose Segmentation Models for Volumetric Medical Images},
  journal={arXiv:2310.15161}, year={2023}, url={https://arxiv.org/abs/2310.15161}
}

@inproceedings{segvol,
  author={Du, Yuxin and Bai, Fan and Huang, Tiejun and Zhao, Bo},
  title={{SegVol}: Universal and Interactive Volumetric Medical Image Segmentation},
  booktitle={Advances in Neural Information Processing Systems}, volume={37}, year={2024},
  url={https://proceedings.neurips.cc/paper_files/paper/2024/hash/c7c7cf10082e454b9662a686ce6f1b6f-Abstract-Conference.html}
}
\endgroup

\clearpage
\appendix
\setcounter{table}{0}
\renewcommand{\thetable}{A\arabic{table}}
\renewcommand{\theHtable}{A\arabic{table}}
\section{Reference systems and decoder}\label{app:specialists}
\paragraph{Segmentation architectures and pretrained decoders.}
U-Net combines a contracting path for context with an expanding path for localization \cite{unet}. Its volumetric extension and V-Net learn segmentation from three-dimensional inputs \cite{unet3d,vnet}. TransUNet combines a transformer encoder with convolutional features to retain spatial detail \cite{transunet}, while nnU-Net configures the segmentation pipeline for a supplied dataset \cite{nnunet}. Promptable medical models also learn volumetric representations: SAM-Med3D accepts spatial point prompts, and SegVol supports semantic and spatial prompts with a zoom-out--zoom-in mechanism \cite{sammed3d,segvol}. These architectures motivate separating learned segmentation representations from the evidence supplied to a controller. The comparisons below report the training and prompting conditions of the evaluated reference systems.

\paragraph{Comparators and shared decoder.}
The reference-system comparisons control either the input prompt or the evaluation cohort (Table~\ref{tab:spec}). CompactUNet was trained on ACDC, and the released nnU-Net ensemble combines 2D and 3D full-resolution networks across five folds \cite{nnunet}. In the automatic-box comparison, SAM~ViT-B and its medical adaptation MedSAM receive the same padded LV box predicted by CompactUNet \cite{sam,medsam}. The lightweight LiteMedSAM and MedSAM2 receive that identical box \cite{lite,medsam2}. An empty localizer prediction produces an empty output mask. We score each binary LV mask before resolving overlap with other classes and use the patient weights in Table~\ref{tab:main}. SAM~2 introduced streaming memory for images and video \cite{sam2}. Our interactive benchmark uses one frozen MedSAM2 checkpoint for all three general-purpose controllers. The decoder processes the target, while the controller receives the context views. For two M\&Ms inputs with nearly orthogonal direction headers, a temporary header correction enabled the released nnU-Net reader without changing voxel arrays or interpolation. The maximum corner displacements were 0.0225 and 0.0263 mm; the other predictions were retained unchanged.

\begin{table*}[t]\centering
\caption{\textbf{Supervised and promptable reference systems.} Every method is evaluated on all 50 ACDC and 136 M\&Ms patients. Supervised and promptable outputs use the same targets and patient weighting as the corresponding main comparisons.}\label{tab:spec}
\small\setlength{\tabcolsep}{2.2pt}\begin{tabular*}{\linewidth}{@{\extracolsep{\fill}}llrrrrrr@{}}\toprule
 & & \multicolumn{3}{c}{ACDC} & \multicolumn{3}{c}{M\&Ms}\\
\cmidrule(lr){3-5}\cmidrule(l){6-8}System & Source of the mask or prompt & Patients & Dice & IoU & Patients & Dice & IoU\\\midrule
\rowcolor{band}\multicolumn{8}{l}{\strut\textbf{Supervised segmentation}} \\
CompactUNet & Trained on ACDC & 50 & 0.856 & 0.797 & 136 & 0.728 & 0.675 \\
nnU-Net & ACDC ensemble & 50 & 0.921 & 0.884 & 136 & 0.894 & 0.855 \\
\midrule
\rowcolor{band}\multicolumn{8}{l}{\strut\textbf{Learned prompts}} \\
MedSAM-Agent + MedSAM2 & Released controller & 50 & 0.355 & 0.250 & 136 & 0.447 & 0.370 \\
\midrule
\rowcolor{band}\multicolumn{8}{l}{\strut\textbf{Shared automatic box}} \\
SAM ViT-B & CompactUNet box & 50 & 0.805 & 0.726 & 136 & 0.704 & 0.639 \\
MedSAM ViT-B & CompactUNet box & 50 & 0.892 & 0.864 & 136 & 0.745 & 0.703 \\
LiteMedSAM & CompactUNet box & 50 & 0.886 & 0.850 & 136 & 0.755 & 0.714 \\
MedSAM2 & CompactUNet box & 50 & 0.829 & 0.763 & 136 & 0.736 & 0.688 \\
\bottomrule\end{tabular*}

\end{table*}

\paragraph{Comparison with the released agent.}
The prespecified comparison with MedSAM-Agent matched the target, frozen MedSAM2 checkpoint and five-edit budget. We used the released Qwen3-VL-8B policy with its 512-pixel grounding, native action parser and stopping rule \cite{agent}. Active \ModelSol{} exceeded MedSAM-Agent by \EstCI{0.332}{0.276}{0.387} Dice on ACDC and \EstCI{0.184}{0.162}{0.207} on M\&Ms. \ModelHy{} and \ModelLuna{} achieved lower Dice than the released policy on both cohorts. MedSAM-Agent's first-mask Dice was 0.342 on ACDC and 0.439 on M\&Ms; review added \(+0.013\) and \(+0.008\), respectively. It made at least two edits on 95 ACDC targets and 247 M\&Ms targets. Review increased Dice on 53 ACDC targets and reduced it on 16; on M\&Ms, it increased Dice on 94 and reduced it on 18. Most of the observed difference from \ModelSol{} was already present in the first-mask scores.

\section{Case selection and trace scoring}\label{app:examples}
Figure~\ref{fig:examples} shows four distinct ACDC test patients selected by the signed Dice change for \ModelSol{}. Eligible targets required a visible expert cavity and two valid outputs. Direct cases pair D0 and D1 from independent runs; Interactive cases pair the first and submitted masks within an active session containing at least two edits. We selected the target nearest the median of each improvement or deterioration group, resolving ties by the original target order. The eligible Direct groups contained 645 improvements and 298 deteriorations; the Interactive groups contained 75 and 24, respectively. The model received zero labeled examples. Slice indices start at zero. For comparison, we retrieved the other controllers' submissions on the same targets under the same policy. Active controllers could select different views. Each crop includes all displayed predictions and the expert outline. Crop boxes and expert contours were added after inference. Table~\ref{tab:review} counts all assigned targets in the matched cohorts.

We score the first and submitted masks separately from their version indices. Different mask versions can have equal Dice, and the submitted version can precede the latest edit. A valid session with no edit uses the initial empty mask for both scores. An invalid terminal response receives zero for both. The all-target overlap endpoint includes empty references, while the phase analysis uses expert-positive targets.

The phase analysis in Eq.~\eqref{eq:phase} pairs identical expert-positive targets across policies. The first-to-final distributions include all assigned Interactive targets and the released MedSAM-Agent on the same cohort. We verify the additive identity in Eq.~\eqref{eq:decomposition} separately for every patient before calculating its cohort mean and interval.

\section{Resource use and receipt coverage}\label{app:cost}
\begin{table*}[t]\centering
\caption{\textbf{Total tokens across all evidence policies.} Total is input plus output tokens per target, in thousands. Brackets give 95\% patient-bootstrap intervals. Ratio divides the total by the same controller's target-only mean within each mode.}\label{tab:cost-full}
\small\setlength{\tabcolsep}{2.3pt}\begin{tabular*}{\linewidth}{@{\extracolsep{\fill}}llrlrl@{}}\toprule
 & & \multicolumn{2}{c}{ACDC} & \multicolumn{2}{c}{M\&Ms} \\
\cmidrule(lr){3-4}\cmidrule(l){5-6}
Controller & Policy & Total (k), 95\% CI & Ratio & Total (k), 95\% CI & Ratio \\
\midrule\multicolumn{6}{l}{\textbf{Direct}} \\
OpenAI GPT-6.1 Sol & D0 Target & \EstCI{51.3}{49.8}{52.8} & \(1.00\times\) & \EstCI{55.7}{54.5}{57.0} & \(1.00\times\) \\
 & D1 Fixed & \EstCI{68.9}{68.2}{69.8} & \(1.34\times\) & \EstCI{71.5}{70.7}{72.3} & \(1.28\times\) \\
 & D2 Precommit & \EstCI{68.3}{67.7}{68.9} & \(1.33\times\) & \EstCI{70.1}{69.7}{70.6} & \(1.26\times\) \\
 & D3 Sequential & \EstCI{67.1}{66.9}{67.3} & \(1.31\times\) & \EstCI{68.5}{68.3}{68.7} & \(1.23\times\) \\
 & D4 Indexed & \EstCI{68.5}{68.3}{68.7} & \(1.34\times\) & \EstCI{69.7}{69.6}{69.9} & \(1.25\times\) \\
Tencent Hy4 flash & D0 Target & \EstCI{34.2}{32.7}{35.6} & \(1.00\times\) & \EstCI{36.8}{36.0}{37.5} & \(1.00\times\) \\
 & D1 Fixed & \EstCI{52.4}{50.6}{54.1} & \(1.53\times\) & \EstCI{54.7}{54.0}{55.5} & \(1.49\times\) \\
 & D2 Precommit & \EstCI{63.5}{61.1}{65.5} & \(1.85\times\) & \EstCI{67.1}{66.0}{68.2} & \(1.82\times\) \\
 & D3 Sequential & \EstCI{55.0}{53.3}{56.6} & \(1.61\times\) & \EstCI{58.2}{57.3}{59.1} & \(1.58\times\) \\
 & D4 Indexed & \EstCI{57.6}{55.9}{59.0} & \(1.68\times\) & \EstCI{61.3}{60.1}{62.5} & \(1.67\times\) \\
OpenAI GPT-6 Luna & D0 Target & \EstCI{40.4}{39.5}{41.4} & \(1.00\times\) & \EstCI{39.9}{39.5}{40.3} & \(1.00\times\) \\
 & D1 Fixed & \EstCI{67.2}{65.8}{68.6} & \(1.66\times\) & \EstCI{68.1}{67.1}{69.2} & \(1.71\times\) \\
 & D2 Precommit & \EstCI{97.2}{93.8}{100.8} & \(2.41\times\) & \EstCI{98.3}{96.2}{100.4} & \(2.46\times\) \\
 & D3 Sequential & \EstCI{68.9}{66.7}{71.3} & \(1.71\times\) & \EstCI{68.6}{67.6}{69.6} & \(1.72\times\) \\
 & D4 Indexed & \EstCI{83.7}{81.2}{86.1} & \(2.07\times\) & \EstCI{85.1}{83.6}{86.6} & \(2.13\times\) \\
\midrule\multicolumn{6}{l}{\textbf{Interactive}} \\
OpenAI GPT-6.1 Sol & Target & \EstCI{68.6}{64.6}{73.0} & \(1.00\times\) & \EstCI{63.3}{62.1}{64.6} & \(1.00\times\) \\
 & Fixed & \EstCI{92.7}{88.8}{97.1} & \(1.35\times\) & \EstCI{87.7}{86.4}{89.2} & \(1.39\times\) \\
 & Active & \EstCI{89.1}{85.6}{93.1} & \(1.30\times\) & \EstCI{87.2}{86.1}{88.3} & \(1.38\times\) \\
Tencent Hy4 flash & Target & \EstCI{102.8}{85.0}{124.2} & \(1.00\times\) & \EstCI{290.5}{281.5}{298.7} & \(1.00\times\) \\
 & Fixed & \EstCI{138.7}{114.2}{168.0} & \(1.35\times\) & \EstCI{400.7}{388.5}{411.9} & \(1.38\times\) \\
 & Active & \EstCI{157.2}{127.3}{192.7} & \(1.53\times\) & \EstCI{470.3}{456.1}{483.2} & \(1.62\times\) \\
OpenAI GPT-6 Luna & Target & \EstCI{64.4}{62.7}{66.3} & \(1.00\times\) & \EstCI{76.7}{75.4}{77.9} & \(1.00\times\) \\
 & Fixed & \EstCI{104.3}{97.8}{111.5} & \(1.62\times\) & \EstCI{117.0}{113.8}{120.3} & \(1.53\times\) \\
 & Active & \EstCI{95.5}{92.3}{99.1} & \(1.48\times\) & \EstCI{108.8}{106.8}{110.8} & \(1.42\times\) \\
\bottomrule\end{tabular*}

\end{table*}

\begin{table*}[t]\centering
\caption{\textbf{Tool interactions and elapsed time.} Entries are per-target means with equal patient weighting on the cost sets. Requests count completed tool exchanges; MRI and Edits count accepted views and decoder updates. Seconds measures the deployed session, including service and tool latency.}\label{tab:cost-actions}
\small\setlength{\tabcolsep}{1.8pt}\begin{tabular*}{\linewidth}{@{\extracolsep{\fill}}llrrrrrrrr@{}}\toprule
 & & \multicolumn{4}{c}{ACDC} & \multicolumn{4}{c}{M\&Ms} \\
\cmidrule(lr){3-6}\cmidrule(l){7-10}
Controller & Policy & Requests & MRI & Edits & Seconds & Requests & MRI & Edits & Seconds \\
\midrule\multicolumn{10}{l}{\textbf{Direct}} \\
OpenAI GPT-6.1 Sol & D0 Target & 2.00 & 1.00 & 0.00 & 72.1 & 2.00 & 1.00 & 0.00 & 70.5 \\
 & D1 Fixed & 4.00 & 3.00 & 0.00 & 75.2 & 4.00 & 3.00 & 0.00 & 70.9 \\
 & D2 Precommit & 4.00 & 3.00 & 0.00 & 76.9 & 4.00 & 3.00 & 0.00 & 73.3 \\
 & D3 Sequential & 4.00 & 3.00 & 0.00 & 71.9 & 4.00 & 3.00 & 0.00 & 68.5 \\
 & D4 Indexed & 4.00 & 3.00 & 0.00 & 71.9 & 4.00 & 3.00 & 0.00 & 67.8 \\
Tencent Hy4 flash & D0 Target & 2.15 & 0.94 & 0.00 & 60.6 & 2.30 & 0.96 & 0.00 & 65.3 \\
 & D1 Fixed & 3.77 & 2.82 & 0.00 & 77.2 & 3.86 & 2.89 & 0.00 & 83.6 \\
 & D2 Precommit & 3.98 & 2.83 & 0.00 & 88.7 & 4.09 & 2.88 & 0.00 & 98.5 \\
 & D3 Sequential & 3.79 & 2.84 & 0.00 & 81.3 & 3.87 & 2.88 & 0.00 & 87.7 \\
 & D4 Indexed & 3.81 & 2.83 & 0.00 & 80.8 & 3.91 & 2.88 & 0.00 & 89.3 \\
OpenAI GPT-6 Luna & D0 Target & 2.02 & 1.00 & 0.00 & 46.9 & 2.01 & 1.00 & 0.00 & 47.5 \\
 & D1 Fixed & 4.00 & 3.00 & 0.00 & 55.3 & 4.00 & 3.00 & 0.00 & 57.0 \\
 & D2 Precommit & 4.33 & 3.00 & 0.00 & 57.4 & 4.36 & 3.00 & 0.00 & 60.5 \\
 & D3 Sequential & 4.01 & 3.00 & 0.00 & 55.4 & 4.01 & 3.00 & 0.00 & 57.8 \\
 & D4 Indexed & 4.01 & 3.00 & 0.00 & 55.4 & 4.01 & 3.00 & 0.00 & 57.7 \\
\midrule\multicolumn{10}{l}{\textbf{Interactive}} \\
OpenAI GPT-6.1 Sol & Target & 3.37 & 1.00 & 1.29 & 55.8 & 3.36 & 1.00 & 1.31 & 46.1 \\
 & Fixed & 5.49 & 3.00 & 1.29 & 60.9 & 5.43 & 3.00 & 1.16 & 50.7 \\
 & Active & 5.37 & 3.00 & 1.21 & 58.3 & 5.44 & 3.00 & 1.18 & 50.8 \\
Tencent Hy4 flash & Target & 7.25 & 0.98 & 2.13 & 86.8 & 22.19 & 0.98 & 0.10 & 126.0 \\
 & Fixed & 9.83 & 2.93 & 2.00 & 97.9 & 27.10 & 2.95 & 0.08 & 156.6 \\
 & Active & 10.31 & 2.93 & 2.05 & 107.9 & 29.29 & 2.96 & 0.09 & 174.9 \\
OpenAI GPT-6 Luna & Target & 3.97 & 1.00 & 1.67 & 65.0 & 4.67 & 1.00 & 0.98 & 73.8 \\
 & Fixed & 6.05 & 3.00 & 1.55 & 72.4 & 6.79 & 3.00 & 0.83 & 76.4 \\
 & Active & 6.15 & 3.00 & 1.68 & 72.9 & 6.88 & 3.00 & 0.79 & 72.8 \\
\bottomrule\end{tabular*}

\end{table*}

The cost comparison retains all terminal outcomes on targets with complete token records, including invalid submissions and abstentions. The shared intersection excludes 3 ACDC and 24 M\&Ms Direct targets, and 7 ACDC and 10 M\&Ms Interactive targets. All patients in the corresponding segmentation cohorts remain represented. Table~\ref{tab:cost-full} reports every policy, and Table~\ref{tab:cost-actions} reports its tool requests, accepted actions and duration. The analysis files retain patient means, input/output components, cache shares, account routes and paired ratio intervals.

\begin{table*}[t]\centering
\caption{\textbf{Observed session totals and archived transport attempts.} Counts cover the frozen assignments across both datasets, before selecting cost-complete targets. M denotes millions of tokens. Cached tokens are a subset of Input. A dash indicates unavailable usage; retry tokens are unrecorded.}\label{tab:cost-ledger}
\small\setlength{\tabcolsep}{2pt}\begin{tabular*}{\linewidth}{@{\extracolsep{\fill}}llrrrrr@{}}\toprule
Controller & Mode & Tasks & Usage receipts & Input (M) & Cached (M) & Output (M)\\
\midrule\multicolumn{7}{l}{\textbf{Frozen terminal sessions}} \\
OpenAI GPT-6.1 Sol & Direct & 21,590 & 21,589 & 1386.08 & 1279.55 & 51.98 \\
OpenAI GPT-6.1 Sol & Interactive & 12,954 & 12,954 & 1035.16 & 967.95 & 17.22 \\
Tencent Hy4 flash & Direct & 21,590 & 21,564 & 991.62 & 628.20 & 193.19 \\
Tencent Hy4 flash & Interactive & 12,954 & 12,937 & 4025.73 & 3748.65 & 141.46 \\
OpenAI GPT-6 Luna & Direct & 21,590 & 21,590 & 1530.03 & 1312.45 & 23.68 \\
OpenAI GPT-6 Luna & Interactive & 12,954 & 12,954 & 1253.27 & 1127.01 & 15.68 \\
\midrule\multicolumn{7}{l}{\textbf{Archived transport attempts}} \\
OpenAI GPT-6.1 Sol & Direct & 5 & 0 & \textemdash & \textemdash & \textemdash \\
OpenAI GPT-6.1 Sol & Interactive & 0 & 0 & \textemdash & \textemdash & \textemdash \\
Tencent Hy4 flash & Direct & 677 & 0 & \textemdash & \textemdash & \textemdash \\
Tencent Hy4 flash & Interactive & 736 & 0 & \textemdash & \textemdash & \textemdash \\
OpenAI GPT-6 Luna & Direct & 7 & 0 & \textemdash & \textemdash & \textemdash \\
OpenAI GPT-6 Luna & Interactive & 42 & 0 & \textemdash & \textemdash & \textemdash \\
\bottomrule\end{tabular*}

\end{table*}

The frozen snapshot contains token records for 103,588 of 103,632 terminal assignments. The remaining 44 assignments retain their segmentation scores but have no terminal usage total. We identified 1467 archived transport attempts on the same assigned targets and account routes before the cutoff; none contained a terminal token receipt (Table~\ref{tab:cost-ledger}). The observed terminal sum is therefore a lower bound on token use for these assignments. It excludes unrecorded transport consumption and other study runs. Billing and credit expenditure require provider account records.

Token totals are taken from the hash-pinned scoring snapshot. Comparison with the available runtime files matched 103,630 terminal receipts, found one missing host receipt and one receipt that differed from the snapshot. The latter retains its frozen usage, duration, tool count and edit count. Its MRI count is recovered from the frozen count of displayed panels minus decoder edits. The receipt audit records these differences separately. One archived transport directory had an unreadable assignment file; its target, policy and timestamp remain identifiable from the directory name, and its token usage is unavailable.

\section{Boundary and terminal-outcome diagnostics}\label{app:diagnostics}
\begin{table*}[t]\centering
\caption{\textbf{Native-grid boundary distance under fixed context.} HD95 is measured in native pixels; lower is better. Each comparison uses targets with valid, nonempty prediction and reference masks under both policies. Entries are means of patient medians, with paired 95\% patient-bootstrap intervals for the change.}\label{tab:boundary}
\small\setlength{\tabcolsep}{2pt}\begin{tabular*}{\linewidth}{@{\extracolsep{\fill}}llrrrrr@{}}\toprule
Cohort & Controller & Target only & Context & Paired change, 95\% CI & Targets & Patients\\
\midrule\multicolumn{7}{l}{\textbf{Direct: fixed context versus target only}} \\
ACDC & OpenAI GPT-6.1 Sol & 3.78 & 3.04 & \EstCI{-0.74}{-1.01}{-0.51} & 975 & 50 \\
 & Tencent Hy4 flash & 37.46 & 25.29 & \EstCI{-12.17}{-14.54}{-9.87} & 863 & 50 \\
 & OpenAI GPT-6 Luna & 28.55 & 17.92 & \EstCI{-10.63}{-13.01}{-8.18} & 923 & 50 \\
M\&Ms & OpenAI GPT-6.1 Sol & 5.52 & 4.42 & \EstCI{-1.09}{-1.39}{-0.84} & 2173 & 136 \\
 & Tencent Hy4 flash & 51.12 & 28.46 & \EstCI{-22.66}{-27.02}{-18.60} & 2012 & 136 \\
 & OpenAI GPT-6 Luna & 40.55 & 32.25 & \EstCI{-8.30}{-10.70}{-5.89} & 2094 & 136 \\
\midrule\multicolumn{7}{l}{\textbf{Interactive: fixed context versus target only}} \\
ACDC & OpenAI GPT-6.1 Sol & 5.33 & 4.69 & \EstCI{-0.64}{-0.94}{-0.37} & 970 & 50 \\
 & Tencent Hy4 flash & 40.08 & 35.81 & \EstCI{-4.27}{-6.76}{-1.78} & 839 & 44 \\
 & OpenAI GPT-6 Luna & 28.36 & 24.23 & \EstCI{-4.12}{-6.86}{-1.69} & 847 & 50 \\
M\&Ms & OpenAI GPT-6.1 Sol & 5.57 & 4.60 & \EstCI{-0.97}{-1.67}{-0.50} & 2187 & 136 \\
 & Tencent Hy4 flash & 35.31 & 31.99 & \EstCI{-3.32}{-6.20}{0.07} & 73 & 5 \\
 & OpenAI GPT-6 Luna & 43.22 & 33.49 & \EstCI{-9.73}{-14.86}{-5.13} & 764 & 134 \\
\bottomrule\end{tabular*}

\end{table*}

Boundary and terminal-outcome analyses separate contour placement from empty-mask and format failures. Table~\ref{tab:boundary} compares fixed context with target-only viewing on the jointly eligible masks. The accompanying analysis includes the remaining context policies and records the eligible patients and targets for each comparison. HD95 is undefined when either mask is empty, so the all-target Dice and IoU endpoints remain the primary overlap measures.

\begin{table*}[t]\centering
\caption{\textbf{Terminal outcomes with zero overlap score.} Invalid includes abstention. Empty FP is a nonempty prediction against an empty reference; Empty FN is an empty prediction against a positive reference. Zero overlap counts valid nonempty masks that miss a nonempty reference. The categories are disjoint.}\label{tab:outcomes}
\small\setlength{\tabcolsep}{1.5pt}\begin{tabular*}{\linewidth}{@{\extracolsep{\fill}}llrrrrrrrr@{}}\toprule
 & & \multicolumn{4}{c}{ACDC} & \multicolumn{4}{c}{M\&Ms} \\
\cmidrule(lr){3-6}\cmidrule(l){7-10}
Controller & Policy & Invalid & Empty FP & Empty FN & Zero overlap & Invalid & Empty FP & Empty FN & Zero overlap \\
\midrule\multicolumn{10}{l}{\textbf{Direct}} \\
OpenAI GPT-6.1 Sol & D0 Target & 2 & 98 & 0 & 75 & 61 & 966 & 2 & 160 \\
 & D1 Fixed & 1 & 97 & 0 & 36 & 49 & 803 & 13 & 41 \\
 & D3 Sequential & 6 & 95 & 0 & 49 & 43 & 904 & 1 & 121 \\
Tencent Hy4 flash & D0 Target & 65 & 93 & 2 & 165 & 157 & 980 & 8 & 460 \\
 & D1 Fixed & 64 & 96 & 0 & 85 & 128 & 995 & 8 & 214 \\
 & D3 Sequential & 53 & 97 & 0 & 143 & 158 & 981 & 5 & 394 \\
OpenAI GPT-6 Luna & D0 Target & 36 & 95 & 1 & 304 & 93 & 994 & 1 & 699 \\
 & D1 Fixed & 29 & 92 & 0 & 139 & 129 & 968 & 0 & 428 \\
 & D3 Sequential & 38 & 93 & 0 & 202 & 154 & 960 & 0 & 565 \\
\midrule\multicolumn{10}{l}{\textbf{Interactive}} \\
OpenAI GPT-6.1 Sol & Target & 2 & 93 & 1 & 55 & 0 & 927 & 9 & 162 \\
 & Fixed & 0 & 95 & 5 & 26 & 0 & 693 & 13 & 52 \\
 & Active & 0 & 97 & 4 & 27 & 0 & 754 & 15 & 61 \\
Tencent Hy4 flash & Target & 58 & 87 & 60 & 177 & 1,384 & 47 & 1,183 & 15 \\
 & Fixed & 52 & 86 & 70 & 134 & 821 & 47 & 1,574 & 8 \\
 & Active & 59 & 87 & 60 & 125 & 1,107 & 47 & 1,376 & 11 \\
OpenAI GPT-6 Luna & Target & 44 & 91 & 29 & 142 & 669 & 636 & 359 & 367 \\
 & Fixed & 41 & 92 & 48 & 133 & 667 & 520 & 574 & 232 \\
 & Active & 57 & 90 & 51 & 132 & 888 & 475 & 604 & 219 \\
MedSAM-Agent & Released & 0 & 99 & 0 & 105 & 0 & 1,035 & 0 & 92 \\
\bottomrule\end{tabular*}

\end{table*}

Table~\ref{tab:outcomes} reports four distinct failure outcomes on the full segmentation cohorts. The underlying count table also includes valid double-empty pairs and nonempty masks with positive overlap, making the classification exhaustive. For example, on M\&Ms the fixed Direct policy reduced nonempty zero-overlap predictions for \ModelSol{} from 160 to 41 targets, while empty-reference false positives decreased from 966 to 803. In Interactive mode, MedSAM-Agent produced valid outputs on every assigned target; its zero-overlap counts describe mask placement and empty-reference predictions under its released policy.
\clearpage
\section{Prompts and tool interfaces}\label{app:prompts}
Each policy specifies the anatomical target, native coordinates, permitted views and submission rule. All three general-purpose controllers receive the same task text for a given policy. Their clients supply the model settings and system instructions. The eight prompts in \path{prompts/task-prompts.json} match the \href{https://github.com/jukieCheung/MedSegHarness/blob/5bb56d1d05140b54494130fa9c3ec28ab290b1fb/cardiac_harness/prompts.json}{public prompt file}. The \href{https://github.com/jukieCheung/MedSegHarness/blob/5bb56d1d05140b54494130fa9c3ec28ab290b1fb/docs/harness.md}{offline demo} runs all eight policies on a synthetic cine volume. The \href{https://jukiecheung.github.io/MedSegHarness-overview/}{case viewer} displays the four ACDC examples in Fig.~\ref{fig:examples}.

\begin{table*}[t]\centering
\caption{\textbf{Controller tools and output contracts.} All spatial coordinates refer to the target's native grid. Each call also includes the latest cursor. View choices are limited to the assigned policy and available scan images.}\label{tab:prompt-tools}
\small\setlength{\tabcolsep}{4pt}\renewcommand{\arraystretch}{1.12}
\begin{tabular*}{\linewidth}{@{\extracolsep{\fill}}ll>{\raggedright\arraybackslash}p{.35\linewidth}>{\raggedright\arraybackslash}p{.36\linewidth}@{}}\toprule
Mode & Tool & Arguments beyond cursor & Accepted result \\
\midrule
Direct & \texttt{get\_view} & \texttt{view}; optional native \texttt{center\_xy} for zoom; \texttt{also\_commit} for D2; \texttt{image\_id} for D4 retrieval & MRI panel, native geometry, crop/display mapping and remaining view budget \\
 & \texttt{segment\_polygon} & \texttt{raw\_json}: target identity and dimensions, coordinate space, structure, status and polygon vertices & First submission locked; valid geometry rasterized on the assigned grid \\
\midrule
Interactive & \texttt{inspect} & \texttt{view}: target or permitted context & MRI panel, source slice/phase and native image rectangle \\
 & \texttt{edit} & \texttt{mode}: box, positive or negative; \texttt{xy}: native integer coordinates & New mask version and target-mask overlay \\
 & \texttt{finish} & \texttt{version}: a recorded mask index, including the initial empty mask & Selected mask becomes the submitted prediction \\
\bottomrule
\end{tabular*}
\end{table*}

\subsection{Direct task and output instructions}
Each Direct prompt concatenates the shared task text, one policy clause and the shared output instructions, in that order. The task text establishes the target and coordinate convention:
\begin{quote}\small\raggedright
\DirectTaskText
\end{quote}
The shared output instructions specify the submitted contour and terminal statuses:
\begin{quote}\small\raggedright
\DirectOutputText
\end{quote}
The five policy clauses are:
\begin{description}\small
\item[D0.] \DirectPolicyZero
\item[D1.] \DirectPolicyOne
\item[D2.] \DirectPolicyTwo
\item[D3.] \DirectPolicyThree
\item[D4.] \DirectPolicyFour
\end{description}
The tool schema restricts the available views for each assigned target. D2 adds the \texttt{also\_commit} field to the image request, and D4 adds indexed retrieval through \texttt{image\_id}. These fields implement the different access rules while retaining the same native-coordinate polygon format. Context observations carry their source slice and phase; the submission metadata identify the original target.

\subsection{Interactive task and policy clauses}
Each Interactive prompt concatenates the following shared text with one policy clause:
\begin{quote}\small\raggedright
\InteractiveTaskText
\end{quote}
The three policy clauses are:
\begin{description}\small
\item[Target-only.] \InteractivePolicyTarget
\item[Fixed.] \InteractivePolicyFixed
\item[Active.] \InteractivePolicyActive
\end{description}
The renderer returns the target geometry and the rectangle occupied by the native image on the grounding canvas. Spatial prompts use native integer pixels. Each accepted edit produces a numbered mask and a green overlay on the target image. The controller can use that feedback to request another edit or select an existing version. The decoder receives the target image and spatial prompts; the additional MRI views enter the controller's observation history.

\subsection{Tool arguments and returned evidence}
Table~\ref{tab:prompt-tools} summarizes the arguments exposed to the controller. Every action carries the latest \texttt{cursor}. Accepted image requests and Interactive actions return its successor. A Direct image response includes native target dimensions, the source slice and phase, crop bounds, the image rectangle, remaining views and the coordinate mapping. D4 also returns an evidence index containing image identifiers and their locations in the scan. An Interactive response includes the assigned target, current mask version and, when an image is returned, its rectangle on the canvas. Image bytes accompany these textual fields. Direct submission returns a lock acknowledgment; its rasterized mask enters evaluation.

The observation and edit records reconstruct the information available at every decision. Rejected requests return an error and retain the last accepted state. The controller receives MRI views, its actions and automatic mask feedback; reference masks and overlap scores enter retrospective evaluation. The Direct first-submission rule and Interactive version-selection rule are enforced by the corresponding tools.

\subsection{Released MedSAM-Agent reference}
The released MedSAM-Agent uses its native action instructions and parser with the target description:
\begin{quote}\small\raggedright
left ventricular blood pool (LV cavity, include papillary muscles) on this short-axis cardiac MRI
\end{quote}
Its policy generates spatial actions or a stop action under the released inference procedure. The comparison retains the shared frozen MedSAM2 checkpoint, target images and five-edit limit. The released controller receives target-mask feedback under that procedure; it uses its native action representation, whereas the three general-purpose controllers use the tools in Table~\ref{tab:prompt-tools}. These interfaces preserve the trained policy's action semantics and make the additional slice--phase access in MSH explicit.

\end{document}